\IfFileExists{sn-jnl.cls}{%
  \documentclass[pdflatex,sn-mathphys-num]{sn-jnl}\def\snclassavailable{1}%
}{%
  \documentclass[11pt]{article}\def\snclassavailable{0}%
}

\usepackage{graphicx}
\usepackage{multirow}
\usepackage{amsmath,amssymb,amsfonts}
\usepackage{amsthm}
\usepackage{mathrsfs}
\usepackage[title]{appendix}
\usepackage{xcolor}
\usepackage{textcomp}
\usepackage{booktabs}
\usepackage{algorithm}
\usepackage{algpseudocode}
\usepackage{tikz}
\usetikzlibrary{arrows.meta,positioning,calc,decorations.pathreplacing,fit,backgrounds}
\usepackage{pgfplots}
\pgfplotsset{compat=1.16}

\ifnum\snclassavailable=0 
\makeatletter
\usepackage[a4paper,margin=2.6cm]{geometry}
\usepackage[numbers,sort&compress]{natbib}
\newtheoremstyle{thmstyleone}{\topsep}{\topsep}{\itshape}{}{\bfseries}{.}{.5em}{}
\newtheoremstyle{thmstyletwo}{\topsep}{\topsep}{\normalfont}{}{\itshape}{.}{.5em}{}
\newtheoremstyle{thmstylethree}{\topsep}{\topsep}{\normalfont}{}{\bfseries}{.}{.5em}{}

\let\sn@origtitle\title
\renewcommand{\title}[2][]{\sn@origtitle{#2}}
\gdef\sn@authors{}\gdef\sn@affils{}\gdef\sn@emails{}\gdef\sn@abstract{}\gdef\sn@keywords{}
\renewcommand{\author}{\@ifstar{\sn@author}{\sn@author}}
\newcommand{\sn@author}[2][]{\g@addto@macro\sn@authors{#2\textsuperscript{#1}\quad}}
\newcommand{\affil}{\@ifstar{\sn@affil}{\sn@affil}}
\newcommand{\sn@affil}[2][]{\g@addto@macro\sn@affils{\textsuperscript{#1}#2\par}}
\newcommand{\email}[1]{\g@addto@macro\sn@emails{\texttt{#1}\quad}}
\newcommand{\fnm}[1]{#1}\newcommand{\sur}[1]{#1}

\newcommand{\orgaddress}[1]{#1}\newcommand{\city}[1]{#1}
\newcommand{\country}[1]{#1}

\renewcommand{\abstract}[1]{\gdef\sn@abstract{#1}}
\newcommand{\keywords}[1]{\gdef\sn@keywords{#1}}
\renewcommand{\maketitle}{%
  \begin{center}
    {\LARGE\bfseries\@title\par}\vspace{1.2em}
    {\large\sn@authors\par}\vspace{0.6em}
    {\small\sn@affils}\vspace{0.3em}
    {\small\sn@emails\par}
  \end{center}\vspace{1em}
  \noindent{\small\textbf{Abstract.} \sn@abstract\par}\vspace{0.6em}
  \noindent{\small\textbf{Keywords:} \sn@keywords\par}\vspace{1.5em}}
\newcommand{\backmatter}{\relax}

\makeatother
\fi

\theoremstyle{thmstyleone}
\newtheorem{theorem}{Theorem}
\newtheorem{proposition}{Proposition}
\newtheorem{lemma}{Lemma}
\newtheorem{corollary}{Corollary}
\theoremstyle{thmstyletwo}
\newtheorem{remark}{Remark}

\theoremstyle{thmstylethree}
\newtheorem{definition}{Definition}
\newtheorem{assumption}{Assumption}

\newcommand{\R}{\mathbb{R}}
\newcommand{\Z}{\mathbb{Z}}
\newcommand{\N}{\mathbb{N}}
\newcommand{\one}{\mathbf{1}}
\newcommand{\ind}{\chi}

\newcommand{\ninf}[1]{\left\lVert #1 \right\rVert_{\infty}}
\newcommand{\conv}{\circledast}
\newcommand{\dec}{\operatorname{dec}}
\newcommand{\GAP}{\operatorname{GAP}}
\newcommand{\Id}{\mathrm{I}}
\newcommand{\Dirac}[1]{#1^{\Delta}}
\newcommand{\Kset}{\mathcal{K}}
\newcommand{\Grid}{\mathcal{G}}
\newcommand{\Ext}{\mathcal{E}}
\newcommand{\Read}{\mathcal{R}}
\newcommand{\Sd}{\mathcal{S}}

\begin{document}

\title[Trading Width for Depth]{Trading Width for Depth: Exact and Approximate Serialization of Shallow Neural Networks into Deep Narrow Networks, with an Extension to Convolutional Architectures}

\author*[1]{\fnm{Julian} \sur{Stier}}\email{research@julianstier.com}
\affil*[1]{\orgaddress{\city{Munich}, \country{Germany}}}

\abstract{We study how a trained shallow and wide neural network can be transformed into a deeper and narrower network that computes the same function, either exactly or up to a prescribed uniform error~$\varepsilon$. The construction partitions the $N$ hidden units of the shallow network into $L$ blocks, evaluates one block per layer of the deep network, carries the input forward through dedicated channels and accumulates the partial output sums in further channels. For the ReLU activation the transformation is exact on all of $\R^d$ and yields width $\lceil N/L\rceil+2d+2K$, where $d$ and $K$ are the input and output dimensions. This generalizes a known exact representation result to arbitrary block sizes and thus to a continuous trade-off between width and depth. For twice continuously differentiable activations with a point of non-vanishing derivative we prove an explicit $\varepsilon$--$\delta$ statement with error $\mathcal{O}(L^2\delta)$, improving to $\mathcal{O}(L^2\delta^2)$ when the second derivative vanishes at the operating point. We complement these results with lower bounds showing that depth is necessary and that the width cannot fall below the input dimension. We then transfer the theory to convolutional neural networks. Dirac kernels play the role of identity matrices, zero padding requires a consistency argument, strided convolutions are handled by a space-to-depth reformulation, and inverted residual blocks admit a pipelined serialization. The development culminates in a quantitative theorem for convolutional networks with smooth activations, in which an additional mask channel removes a boundary obstruction caused by zero padding and all constants are independent of the image resolution. Numerical experiments on synthetic data confirm exactness for ReLU networks (errors at machine precision), the predicted $\delta^2$ convergence rate for $\tanh$ networks, and preserved classification accuracy.}


\maketitle
\section{Introduction}\label{sec:intro}

The classical universal approximation theorem states that networks with a single hidden layer of unbounded width can approximate any continuous function on a compact set, provided the activation function is not a polynomial~\cite{cybenko1989,hornik1991,pinkus1999}. In practice, however, deep networks of moderate width are preferred, and a large body of theory explains why depth can be more economical than width~\cite{telgarsky2016benefits,eldan2016power,lu2017width,vardi2022width}. These results are mostly existential: they compare function \emph{classes}. In this work we take a constructive and network-centric view and ask the following question.

\begin{quote}
\emph{Given a concrete, already trained shallow network of width~$N$, can we write down a deeper network of width $m<N$ that computes the same function (exactly, or up to an arbitrarily small uniform error), without retraining?}
\end{quote}

Such a transformation is of interest for several reasons. First, it is a \emph{function-preserving reparameterization} in the spirit of Net2Net~\cite{chen2016net2net} and network morphism~\cite{wei2016morphism}, but in the opposite direction of the width--depth trade-off: width is converted into depth instead of added. Second, it gives a principled initialization for deep narrow networks that inherits everything a wide network has learned. Third, because the sum of several shallow networks is again a shallow network whose hidden units are the union of the individual hidden units, the transformation provides a route for \emph{merging} several networks into a single deep narrow network. Fourth, many modern building blocks are themselves shallow and wide, for example the expansion--projection structure of inverted residual blocks~\cite{sandler2018mobilenetv2} and the position-wise feed-forward sublayers of Transformers~\cite{vaswani2017attention}.

\paragraph{Answer in a nutshell.}
The transformation is possible, and for ReLU networks it is exact. The key idea, which we call \emph{serialization}, is to evaluate the hidden units not in parallel but in $L$ consecutive groups (\emph{blocks}). Each layer of the deep network (i)~carries the input forward unchanged, (ii)~evaluates one block of hidden units, and (iii)~adds the contribution of the previous block to a running sum (Fig.~\ref{fig:overview}). Factorizing the weight matrix does \emph{not} work: in general $\sigma(W_2W_1x)\neq\sigma(W_2\,\sigma(W_1x))$. Serialization avoids this problem because it never splits a single neuron across layers. The transformation is not unlimited, however. Without additional depth the width cannot be reduced, and below a width of the order of the input dimension no depth suffices.

\paragraph{Contributions.}
\begin{enumerate}
\item \emph{Exact block serialization for ReLU networks} (Theorem~\ref{thm:relu-ff}). We give explicit weight matrices for a deep network of width $m=n+2d+2K$ with block size $n=\lceil N/L\rceil$ that computes the shallow network exactly on all of~$\R^d$, together with exact parameter counts. The case $n=1$ recovers a construction of Vardi, Yehudai and Shamir~\cite{vardi2022width}, and the register model of Kidger and Lyons~\cite{kidger2020deepnarrow} is based on the same idea of carrying the input in dedicated neurons. Our contribution here is the tunable block size and the fully explicit, implementation-ready form.
\item \emph{Lower bounds} (Propositions~\ref{prop:depth-necessary} and~\ref{prop:min-width}): depth is necessary, and a first-layer width below the input dimension leaves a strictly positive error. These are elementary versions of sharper results in~\cite{lu2017width,hanin2017minimal,park2021minimum}.
\item \emph{Quantitative $\varepsilon$--$\delta$ serialization for smooth activations} (Theorem~\ref{thm:smooth-ff}) with the explicit bound $\Gamma_L\,\rho(\delta)$, where $\Gamma_L=\mathcal{O}(L^2)$ and $\rho(\delta)=\mathcal{O}(\delta)$, or $\mathcal{O}(\delta^2)$ if $\sigma''(a)=0$. A corollary guarantees identical predictions on a data set once the error is below half the classification margin.
\item \emph{Convolutional networks.} An exact theorem for ReLU CNNs with zero padding (Theorem~\ref{thm:relu-cnn}), extensions to batch normalization, pooling, strided convolutions and inverted residual blocks (Section~\ref{sec:cnn-ext}), the identification of a boundary obstruction for smooth activations with $\sigma(a)\neq 0$ (Proposition~\ref{prop:boundary}), and, as the main result, a quantitative serialization theorem for smooth CNNs with a mask channel and resolution-independent constants (Theorem~\ref{thm:smooth-cnn}).
\item \emph{Experiments} on synthetic data that confirm all predictions (Section~\ref{sec:experiments}).
\end{enumerate}

\paragraph{Outline.}
Section~\ref{sec:related} reviews related work. Section~\ref{sec:prelim} fixes notation and states the problem. Section~\ref{sec:relu-ff} treats exact serialization of ReLU feed-forward networks and Section~\ref{sec:limits} its limits. Section~\ref{sec:smooth-ff} covers smooth activations. Sections~\ref{sec:relu-cnn} and~\ref{sec:smooth-cnn} transfer the results to convolutional networks, culminating in Theorem~\ref{thm:smooth-cnn}. Section~\ref{sec:experiments} reports experiments, and Section~\ref{sec:discussion} discusses limitations and open questions.

\section{Related work}\label{sec:related}

\paragraph{Depth versus width.}
Depth separation results show that some functions computed by deep networks require exponentially larger shallow networks~\cite{telgarsky2016benefits,eldan2016power}. Lu et al.~\cite{lu2017width} studied the dual question from the perspective of width. They proved that ReLU networks of width $d+4$ are universal approximators (in $L^1$), that almost all functions cannot be approximated by networks of width~$d$, and that a wide network cannot in general be approximated by a narrow one unless the latter has polynomially more nodes. They asked whether wide networks can always be approximated by narrow networks of comparable size. Vardi, Yehudai and Shamir~\cite{vardi2022width} answered this question for ReLU networks. They showed that any network with inputs in $\R^d$ can be approximated by a network of width $\mathcal{O}(d)$ whose number of parameters is larger only by a factor of roughly~$L$ (up to logarithmic terms). They also gave an \emph{exact} representation of wide networks by deep narrow ones. In their base case (their Lemma~C.1), a two-layer network of width~$n$ is represented exactly by a network of width $2d+2$ and depth $n+2$, using the decomposition $z=\sigma(z)-\sigma(-z)$ to carry the input. Our Theorem~\ref{thm:relu-ff} is a block-wise generalization of this construction.

\paragraph{Minimal width and deep narrow networks.}
Hanin and Sellke~\cite{hanin2017minimal} showed that the minimal width for ReLU networks to approximate continuous functions on compact sets is $d+1$ for scalar outputs. Park et al.~\cite{park2021minimum} proved that the minimal width for universal approximation of $L^p$ functions with ReLU networks is exactly $\max\{d_x+1,d_y\}$. Kidger and Lyons~\cite{kidger2020deepnarrow} established universal approximation for deep narrow networks of width $d+K+2$ for every continuous non-affine activation with a continuous, non-zero derivative at some point. Their \emph{register model} reorganizes the neurons of shallow networks into a deep network in which some neurons record the input, an idea that underlies our smooth construction as well.

\paragraph{Convolutional networks.}
Zhou~\cite{zhou2020universality} proved universality of deep one-dimensional CNNs with linearly increasing widths, and Yarotsky~\cite{yarotsky2022invariant} studied equivariant approximation including convnets. Closest to our convolutional results is the work of Hwang and Kang~\cite{hwang2023fcnn}. They showed that fully convolutional networks with zero padding are universal approximators of tensor-to-tensor functions, determined the minimal depth for networks with $3\times3$-type kernels, and proved that deep narrow fully convolutional networks with $c_x+c_y+2$ channels are universal. Their activation condition coincides with ours (a point with non-vanishing derivative), and their proof uses a serialized register construction. Lin, Shen and Li~\cite{lin2023fcnn} proved universal approximation of shift-invariant and shift-equivariant functions by deep fully convolutional networks with a constant number of channels. Non-residual variants need at least two channels and kernel size at least two, and these requirements are sharp. The difference to our work is that these results are density statements for function classes, whereas we transform a \emph{given} network. This yields exact equality for ReLU networks and explicit error bounds that depend on the weights of the given network.

\paragraph{Function-preserving transformations.}
Net2Net~\cite{chen2016net2net} introduced function-preserving transformations that make a network wider (Net2\-Wider\-Net) or deeper (Net2\-Deeper\-Net, by inserting identity layers). Network morphism~\cite{wei2016morphism} systematically morphs a trained network into a new one with changed depth, width, kernel size or subnetworks while preserving its function. CompNet~\cite{lu2018compnet} adds compact layers via sparse optimization. LiGO~\cite{wang2023ligo} learns linear growth operators that map the parameters of a small pretrained Transformer to the initialization of a larger one. All of these transformations \emph{add} capacity. Our transformation \emph{reduces} width at the price of depth.

\paragraph{Structural reparameterization and depth compression.}
DiracNets~\cite{zagoruyko2017diracnets} parameterize convolution kernels as a Dirac (identity) kernel plus a residual. After training, the Dirac part and batch normalization fold into ordinary kernels. RepVGG~\cite{ding2021repvgg} trains a multi-branch network and merges the branches into a single $3\times3$ convolution by linearity. DepthShrinker~\cite{fu2022depthshrinker}, Layer Folding~\cite{bendror2022layerfolding} and LayerMerge~\cite{kim2024layermerge} remove activation functions and merge consecutive linear layers to obtain shallower networks. DepthShrinker in particular collapses the inverted residual blocks of MobileNetV2 into single dense convolutions. These methods change the network function and therefore require fine-tuning, and they move in the direction deep~$\to$~shallow. Our pipelined serialization of inverted residual blocks (Proposition~\ref{prop:irb}) can be read as an exact, function-preserving counterpart in the opposite direction.
\section{Preliminaries and problem statement}\label{sec:prelim}

\subsection{Notation}
For $n\in\N$ let $[n]=\{1,\dots,n\}$. Vectors are columns, $\one$ is the all-ones vector and $\Id_n$ the $n\times n$ identity. For $v\in\R^n$ we write $\ninf{v}=\max_i|v_i|$, and for a matrix $M\in\R^{p\times q}$ the induced norm $\ninf{M}=\max_{i}\sum_j|M_{ij}|$ (maximal absolute row sum), so that $\ninf{Mv}\le\ninf{M}\ninf{v}$. An activation $\sigma:\R\to\R$ acts entrywise on vectors. The ReLU is $\sigma(t)=\max\{t,0\}$. For the ReLU we use the abbreviations $v^{+}=\sigma(v)$ and $v^{-}=\sigma(-v)$, so that $v=v^{+}-v^{-}$. Table~\ref{tab:notation} collects the symbols used throughout the paper.

\begin{table}[t]
\caption{Notation used consistently throughout the paper.}\label{tab:notation}
\centering\footnotesize
\begin{tabular}{@{}ll@{}}
\toprule
Symbol & Meaning\\
\midrule
$d$, $K$ & input dimension, output dimension (number of classes)\\
$N$ & width of the shallow network (number of hidden units)\\
$W,b,A,c$ & first-layer weights and biases, output weights and bias of the shallow network\\
$L$ & number of blocks $=$ number of hidden layers of the deep network\\
$n=\lceil N/L\rceil$ & block size\\
$W_j,b_j,A_j$ & weights belonging to block $j\in[L]$\\
$u_j(x)$ & output of block $j$, $u_j(x)=\sigma(W_jx+b_j)$\\
$S_\ell(x)$ & partial sum $\sum_{j<\ell}A_ju_j(x)$ (with $S_1=0$)\\
$m$ & width (number of channels) of the deep network\\
$T_\ell(h)=M_\ell h+\beta_\ell$ & affine map of layer $\ell$ of the deep network\\
$h_\ell$ & hidden state after layer $\ell$ of the deep network\\
$a$, $\delta$ & operating point and scale of the smooth carry\\
$\tau_\delta$, $\dec$ & carry map and decoding map (Section~\ref{sec:smooth-ff})\\
$\hat x_\ell,\hat u_\ell,\hat s_\ell$ & quantities represented by the smooth deep network\\
$\rho(\delta)$, $\Gamma_L$ & carry error and error amplification factor\\
$C$, $\Grid$ & number of input channels, pixel grid of a CNN\\
$r,r'$, $\kappa$ & kernel sizes of $W$ and $A$ in a CNN, $\kappa=\max\{r,r'\}$\\
$\conv$, $\Ext$, $\Read$ & convolution, zero extension, read-out (identity or GAP)\\
$\Dirac{M}$ & Dirac kernel carrying the matrix $M$ at its centre tap\\
$\mu$, $\theta$ & mask channel $\mu=\sigma(\theta)\ind_\Grid$ and its pre-activation constant\\
$\ind_\Grid$ & indicator function of the pixel grid $\Grid$\\
\bottomrule
\end{tabular}
\end{table}

\subsection{Shallow and deep networks}

\begin{definition}[Shallow network]\label{def:shallow}
A \emph{shallow network} of width $N$ with activation $\sigma$ is a map $f:\R^d\to\R^K$,
\begin{equation}\label{eq:shallow}
f(x)=A\,\sigma(Wx+b)+c,\qquad W\in\R^{N\times d},\ b\in\R^N,\ A\in\R^{K\times N},\ c\in\R^K.
\end{equation}
\end{definition}

\begin{definition}[Deep network]\label{def:deep}
A \emph{deep network} with $L$ hidden layers of widths $m_1,\dots,m_L$ is a map $g:\R^d\to\R^K$ defined by
\begin{equation}\label{eq:deep}
h_0=x,\qquad h_\ell=\sigma\big(T_\ell(h_{\ell-1})\big)\ (\ell\in[L]),\qquad g(x)=T_{L+1}(h_L),
\end{equation}
with affine maps $T_\ell(h)=M_\ell h+\beta_\ell$, $M_\ell\in\R^{m_\ell\times m_{\ell-1}}$, $m_0=d$, $m_{L+1}=K$. Its \emph{width} is $m=\max_\ell m_\ell$.
\end{definition}

\begin{definition}[Serialization]\label{def:serialization}
Let $f$ be a shallow network of width $N$ and let $\Kset\subset\R^d$. A deep network $g$ of width $m<N$ is an \emph{exact serialization} of $f$ on $\Kset$ if $g(x)=f(x)$ for all $x\in\Kset$. It is an \emph{$\varepsilon$-serialization} if $\sup_{x\in\Kset}\ninf{g(x)-f(x)}\le\varepsilon$.
\end{definition}

\paragraph{Problem.} Given $f$, a target width $m<N$ and $\varepsilon\ge0$, construct an ($\varepsilon$-)serialization of $f$, or prove that none exists.

\subsection{Block decomposition}
Let $L\in\N$ and $n=\lceil N/L\rceil$. If $L\nmid N$ ($L$ does not divide $N$), we append $nL-N$ \emph{dummy units} with zero rows in $W$, zero entries in $b$ and zero columns in $A$. These units output $\sigma(0)$, which is multiplied by zero weights, so~$f$ is unchanged. We then partition
\begin{equation}\label{eq:blocks}
W=\begin{pmatrix}W_1\\ \vdots\\ W_L\end{pmatrix},\quad
b=\begin{pmatrix}b_1\\ \vdots\\ b_L\end{pmatrix},\quad
A=\begin{pmatrix}A_1&\cdots&A_L\end{pmatrix},\qquad
W_j\in\R^{n\times d},\ b_j\in\R^n,\ A_j\in\R^{K\times n},
\end{equation}
and define the block outputs and partial sums
\begin{equation}\label{eq:partial-sums}
u_j(x)=\sigma(W_jx+b_j),\qquad S_\ell(x)=\sum_{j=1}^{\ell-1}A_ju_j(x)\quad(\ell\in[L+1]),\qquad S_1\equiv0.
\end{equation}

\begin{lemma}[Block decomposition]\label{lem:block}
For every $x\in\R^d$ we have $f(x)=\sum_{j=1}^LA_ju_j(x)+c=S_L(x)+A_Lu_L(x)+c$, and $S_{\ell+1}=S_\ell+A_\ell u_\ell$ for $\ell\in[L]$.
\end{lemma}
\begin{proof}
Since $\sigma$ acts entrywise, $\sigma(Wx+b)$ is the concatenation of the vectors $u_1(x),\dots,u_L(x)$. Multiplying by $A$ in the partitioned form~\eqref{eq:blocks} gives $A\sigma(Wx+b)=\sum_jA_ju_j(x)$. The recursion for $S_\ell$ follows directly from~\eqref{eq:partial-sums}.
\end{proof}

Lemma~\ref{lem:block} is the only structural property of shallow networks that we use: the output is a \emph{sum} of contributions of independent blocks. The deep network computes this sum sequentially.

\begin{lemma}[ReLU identities]\label{lem:relu-id}
For the ReLU and all $t\in\R$: (i)~$\sigma(t)-\sigma(-t)=t$; (ii)~$\sigma(t)=t$ if $t\ge0$; (iii)~$\sigma(\sigma(t))=\sigma(t)$. In particular, for every vector $v$, the pair $(v^{+},v^{-})$ is non-negative and $\sigma$ acts on it as the identity.
\end{lemma}
\begin{proof}
(i) If $t\ge0$ the left-hand side equals $t-0$, and if $t<0$ it equals $0-(-t)=t$. (ii) holds by definition, and (iii) follows from (ii) because $\sigma(t)\ge0$.
\end{proof}

\section{Exact serialization of ReLU feed-forward networks}\label{sec:relu-ff}

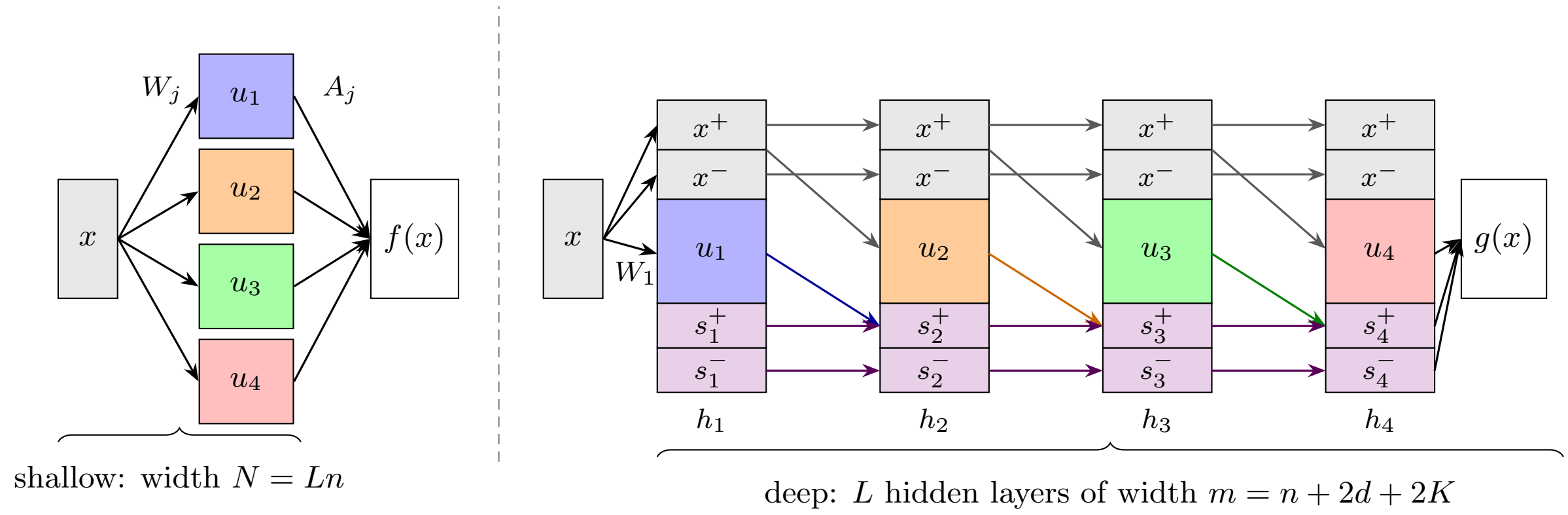
\begin{figure}[t]
\centering
\resizebox{\textwidth}{!}{%
\begin{tikzpicture}[x=1cm,y=1cm,font=\footnotesize,
  carry/.style={draw,fill=gray!18},
  accs/.style={draw,fill=violet!18},
  arr/.style={-{Stealth[length=1.8mm]},semithick}]
  \def\bcol{{"blue!30","orange!40","green!35","red!25"}}
  \node[carry,minimum width=0.6cm,minimum height=1.2cm] (xs) at (0,2.05) {$x$};
  \foreach \j/\c in {1/blue!30,2/orange!40,3/green!35,4/red!25}{
    \node[draw,fill=\c,minimum width=0.95cm,minimum height=0.85cm] (u\j) at (1.6,4.45-\j*0.96) {$u_{\j}$};
    \draw[arr] (xs.east) -- (u\j.west);
  }
  \node[draw,minimum width=0.8cm,minimum height=1.2cm] (fs) at (3.3,2.05) {$f(x)$};
  \foreach \j in {1,...,4}{\draw[arr] (u\j.east) -- (fs.west);}
  \node[font=\scriptsize] at (0.75,3.55) {$W_j$};
  \node[font=\scriptsize] at (2.55,3.55) {$A_j$};
  \draw[decorate,decoration={brace,amplitude=4pt,mirror}] (2.15,0.0) -- node[below=3pt]{shallow: width $N=Ln$} (-0.3,0.0);
  \draw[densely dashed,gray] (4.15,-0.2) -- (4.15,4.4);
  \node[carry,minimum width=0.6cm,minimum height=1.2cm] (xd) at (4.9,2.05) {$x$};
  \foreach \l/\c in {1/blue!30,2/orange!40,3/green!35,4/red!25}{
    \pgfmathsetmacro{\xc}{6.3+2.25*(\l-1)}
    \pgfmathsetmacro{\xl}{\xc-0.55}\pgfmathsetmacro{\xr}{\xc+0.55}
    \draw[accs] (\xl,0.5) rectangle (\xr,0.95) node[midway,font=\scriptsize]{$s^{-}_{\l}$};
    \draw[accs] (\xl,0.95) rectangle (\xr,1.4) node[midway,font=\scriptsize]{$s^{+}_{\l}$};
    \draw[draw,fill=\c] (\xl,1.4) rectangle (\xr,2.45) node[midway]{$u_{\l}$};
    \draw[carry] (\xl,2.45) rectangle (\xr,2.95) node[midway,font=\scriptsize]{$x^{-}$};
    \draw[carry] (\xl,2.95) rectangle (\xr,3.45) node[midway,font=\scriptsize]{$x^{+}$};
    \node[font=\scriptsize] at (\xc,0.22) {$h_{\l}$};
    \coordinate (L\l) at (\xl,0); \coordinate (Rr\l) at (\xr,0);
  }
  \draw[arr] (xd.east) -- (5.75,3.2);
  \draw[arr] (xd.east) -- (5.75,2.7);
  \draw[arr] (xd.east) -- node[pos=0.6,below,font=\scriptsize]{$W_1$} (5.75,1.9);
  \foreach \l/\c in {1/blue!60!black,2/orange!80!black,3/green!50!black}{
    \pgfmathsetmacro{\xr}{6.3+2.25*(\l-1)+0.55}
    \pgfmathsetmacro{\xn}{6.3+2.25*\l-0.55}
    \draw[arr,gray!70!black] (\xr,3.2) -- (\xn,3.2);
    \draw[arr,gray!70!black] (\xr,2.7) -- (\xn,2.7);
    \draw[arr,gray!70!black] (\xr,2.95) -- node[pos=0.55,right=-1pt,font=\scriptsize,yshift=-2pt]{} (\xn,1.95);
    \draw[arr,\c] (\xr,1.9) -- (\xn,1.17);
    \draw[arr,violet!70!black] (\xr,1.17) -- (\xn,1.17);
    \draw[arr,violet!70!black] (\xr,0.72) -- (\xn,0.72);
  }
  \node[draw,minimum width=0.8cm,minimum height=1.2cm] (fd) at (14.3,2.05) {$g(x)$};
  \draw[arr] (13.6,1.9) -- (fd.west);
  \draw[arr] (13.6,1.17) -- (fd.west);
  \draw[arr] (13.6,0.72) -- (fd.west);
  \draw[decorate,decoration={brace,amplitude=4pt,mirror}] (14.9,-0.15) -- node[below=3pt]{deep: $L$ hidden layers of width $m=n+2d+2K$} (5.75,-0.15);
\end{tikzpicture}}
\caption{Serialization of a shallow network with $L=4$ blocks. Left: the shallow network evaluates all blocks $u_1,\dots,u_4$ in parallel. Right: the deep network evaluates block~$\ell$ in hidden layer~$\ell$ (colour coded). The grey channels $x^{\pm}=\sigma(\pm x)$ carry the input forward, block $\ell+1$ is computed from them (weights $W_{\ell+1}$), and the violet channels $s^{\pm}_\ell=\sigma(\pm S_\ell)$ accumulate the partial sums $S_{\ell+1}=S_\ell+A_\ell u_\ell$. The read-out returns $S_L+A_Lu_L+c=f(x)$.}
\label{fig:overview}
\end{figure}

\subsection{Construction}

We fix the ReLU and the block partition~\eqref{eq:blocks}. The hidden state of the deep network consists of five channel groups,
\begin{equation}\label{eq:relu-state}
h_\ell=\big(\,x^{+},\ x^{-},\ u_\ell,\ s^{+}_\ell,\ s^{-}_\ell\,\big)\in\R^{d}\times\R^{d}\times\R^{n}\times\R^{K}\times\R^{K},\qquad s^{\pm}_\ell:=\sigma(\pm S_\ell),
\end{equation}
so the width is $m=2d+n+2K$. We call $x^{\pm}$ the \emph{carry channels}, $u_\ell$ the \emph{block channels} and $s^{\pm}_\ell$ the \emph{accumulator channels}. The affine maps are as follows (empty blocks are zero).

\emph{First layer} ($T_1:\R^d\to\R^m$):
\begin{equation}\label{eq:relu-T1}
M_1=\begin{pmatrix}\Id_d\\-\Id_d\\W_1\\0\\0\end{pmatrix},\qquad \beta_1=\begin{pmatrix}0\\0\\b_1\\0\\0\end{pmatrix}.
\end{equation}

\emph{Hidden layers} $\ell=2,\dots,L$ ($T_\ell:\R^m\to\R^m$):
\begin{equation}\label{eq:relu-Tl}
M_\ell=\begin{pmatrix}
\Id_d & 0 & 0 & 0 & 0\\
0 & \Id_d & 0 & 0 & 0\\
W_\ell & -W_\ell & 0 & 0 & 0\\
0 & 0 & A_{\ell-1} & \Id_K & -\Id_K\\
0 & 0 & -A_{\ell-1} & -\Id_K & \Id_K
\end{pmatrix},\qquad
\beta_\ell=\begin{pmatrix}0\\0\\b_\ell\\0\\0\end{pmatrix}.
\end{equation}

\begin{figure}[t]
\centering
\begin{tikzpicture}[x=1cm,y=1cm,font=\footnotesize]
  \def\xa{0}\def\xb{0.8}\def\xc{1.6}\def\xd{3.4}\def\xe{4.2}\def\xf{5.0}
  \def\ya{0}\def\yb{-0.8}\def\yc{-1.6}\def\yd{-3.4}\def\ye{-4.2}\def\yf{-5.0}
  \fill[gray!20] (\xa,\ya) rectangle (\xb,\yb); \node at (0.4,-0.4) {$\Id_d$};
  \fill[gray!20] (\xb,\yb) rectangle (\xc,\yc); \node at (1.2,-1.2) {$\Id_d$};
  \fill[blue!25] (\xa,\yc) rectangle (\xb,\yd); \node at (0.4,-2.5) {$W_\ell$};
  \fill[blue!25] (\xb,\yc) rectangle (\xc,\yd); \node at (1.2,-2.5) {$-W_\ell$};
  \fill[orange!35] (\xc,\yd) rectangle (\xd,\ye); \node at (2.5,-3.8) {$A_{\ell-1}$};
  \fill[orange!35] (\xc,\ye) rectangle (\xd,\yf); \node at (2.5,-4.6) {$-A_{\ell-1}$};
  \fill[violet!20] (\xd,\yd) rectangle (\xe,\ye); \node at (3.8,-3.8) {$\Id_K$};
  \fill[violet!20] (\xe,\yd) rectangle (\xf,\ye); \node at (4.6,-3.8) {$-\Id_K$};
  \fill[violet!20] (\xd,\ye) rectangle (\xe,\yf); \node at (3.8,-4.6) {$-\Id_K$};
  \fill[violet!20] (\xe,\ye) rectangle (\xf,\yf); \node at (4.6,-4.6) {$\Id_K$};
  \foreach \x in {\xb,\xc,\xd,\xe} \draw[gray!60] (\x,\ya) -- (\x,\yf);
  \foreach \y in {\yb,\yc,\yd,\ye} \draw[gray!60] (\xa,\y) -- (\xf,\y);
  \draw[thick] (\xa,\ya) rectangle (\xf,\yf);
  \node[above] at (0.4,0) {$x^{+}$}; \node[above] at (1.2,0) {$x^{-}$};
  \node[above] at (2.5,0) {$u_{\ell-1}$}; \node[above] at (3.8,0) {$s^{+}_{\ell-1}$}; \node[above] at (4.6,0) {$s^{-}_{\ell-1}$};
  \node[above] at (2.5,0.5) {input channels $h_{\ell-1}$};
  \node[left] at (0,-0.4) {$x^{+}$}; \node[left] at (0,-1.2) {$x^{-}$};
  \node[left] at (0,-2.5) {$u_{\ell}$}; \node[left] at (0,-3.8) {$s^{+}_{\ell}$}; \node[left] at (0,-4.6) {$s^{-}_{\ell}$};
  \node[rotate=90] at (-0.95,-2.5) {output channels $h_\ell$};
  \begin{scope}[xshift=5.7cm]
    \foreach \y in {-0.8,-1.6,-3.4,-4.2} \draw[gray!60] (0,\y) -- (0.6,\y);
    \fill[blue!25] (0,-1.6) rectangle (0.6,-3.4);
    \draw[thick] (0,0) rectangle (0.6,-5.0);
    \node at (0.3,-2.5) {$b_\ell$};
    \node[above] at (0.3,0) {$\beta_\ell$};
  \end{scope}
  \node at (-1.8,-2.5) {$M_\ell=$};
  \draw[decorate,decoration={brace,amplitude=3pt,mirror}] (\xa,-5.15) -- node[below=2pt]{$d$} (\xb,-5.15);
  \draw[decorate,decoration={brace,amplitude=3pt,mirror}] (\xb,-5.15) -- node[below=2pt]{$d$} (\xc,-5.15);
  \draw[decorate,decoration={brace,amplitude=3pt,mirror}] (\xc,-5.15) -- node[below=2pt]{$n$} (\xd,-5.15);
  \draw[decorate,decoration={brace,amplitude=3pt,mirror}] (\xd,-5.15) -- node[below=2pt]{$K$} (\xe,-5.15);
  \draw[decorate,decoration={brace,amplitude=3pt,mirror}] (\xe,-5.15) -- node[below=2pt]{$K$} (\xf,-5.15);
\end{tikzpicture}
\caption{Block structure of the hidden-layer weight matrix $M_\ell$ and bias $\beta_\ell$ in~\eqref{eq:relu-Tl}. White blocks are zero. Grey: carry, blue: evaluation of block $\ell$ from the carried input, orange: contribution of block $\ell-1$ to the accumulator, violet: copy of the accumulator.}
\label{fig:matrix}
\end{figure}
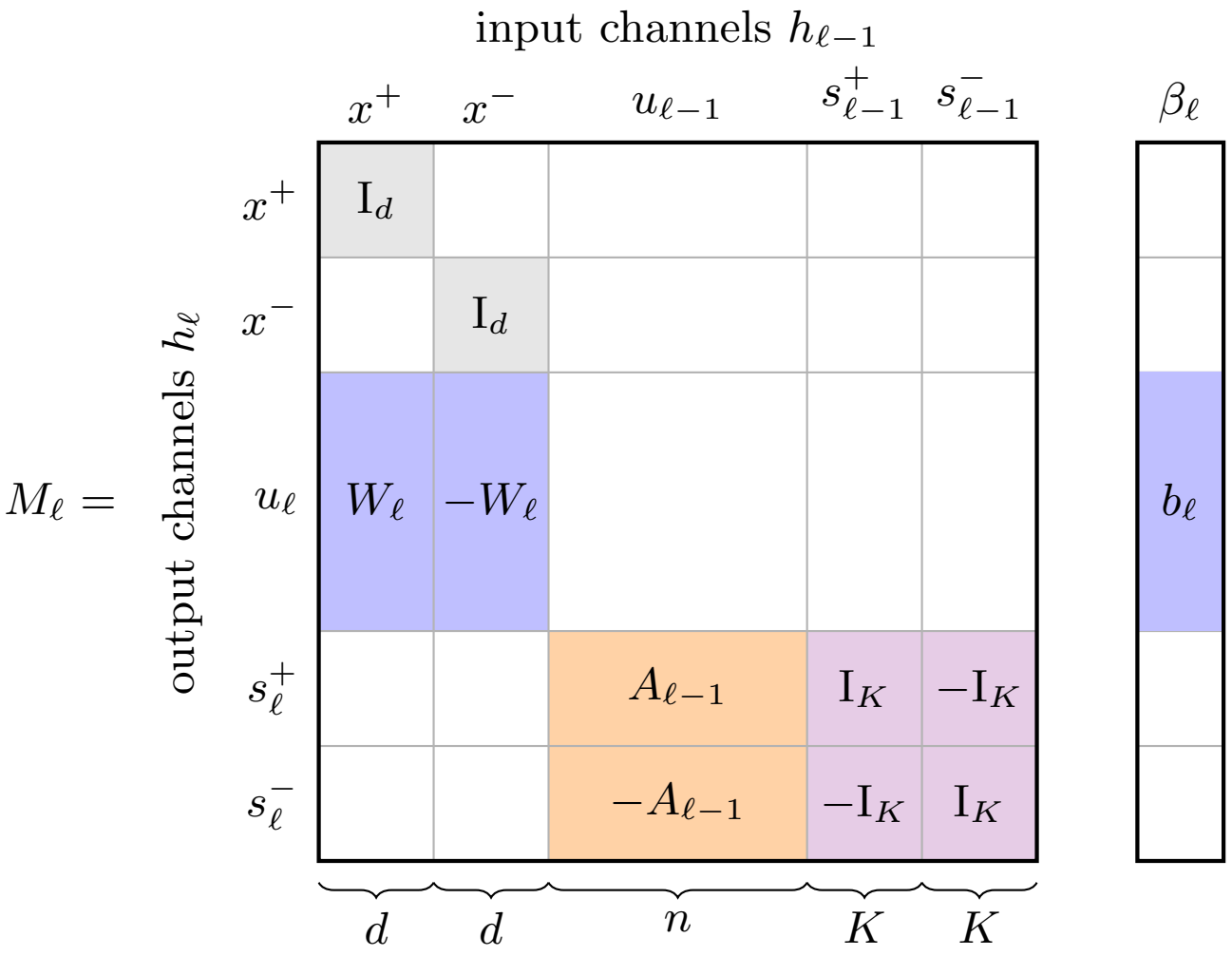

\emph{Read-out} ($T_{L+1}:\R^m\to\R^K$):
\begin{equation}\label{eq:relu-Tout}
M_{L+1}=\begin{pmatrix}0 & 0 & A_L & \Id_K & -\Id_K\end{pmatrix},\qquad \beta_{L+1}=c.
\end{equation}
The block structure of~\eqref{eq:relu-Tl} is visualized in Fig.~\ref{fig:matrix}, and Algorithm~\ref{alg:serialize} summarizes the procedure.

\begin{algorithm}[t]
\caption{Exact block serialization of a ReLU shallow network}\label{alg:serialize}
\begin{algorithmic}[1]
\Require shallow network $(W,b,A,c)$ of width $N$, number of blocks $L$
\Ensure deep network $(M_\ell,\beta_\ell)_{\ell=1}^{L+1}$ of width $m=\lceil N/L\rceil+2d+2K$
\State $n\gets\lceil N/L\rceil$; pad $(W,b,A)$ with $nL-N$ dummy units
\State partition $(W,b,A)$ into blocks $(W_j,b_j,A_j)_{j=1}^L$ as in~\eqref{eq:blocks}
\State $(M_1,\beta_1)\gets$ \eqref{eq:relu-T1}
\For{$\ell=2,\dots,L$}
  \State $(M_\ell,\beta_\ell)\gets$ \eqref{eq:relu-Tl} \Comment{carry, block $\ell$, accumulate block $\ell-1$}
\EndFor
\State $(M_{L+1},\beta_{L+1})\gets$ \eqref{eq:relu-Tout}
\State \Return $(M_\ell,\beta_\ell)_{\ell=1}^{L+1}$
\end{algorithmic}
\end{algorithm}

\subsection{Main result}

\begin{theorem}[Exact block serialization, ReLU]\label{thm:relu-ff}
Let $\sigma$ be the ReLU, let $f$ be a shallow network~\eqref{eq:shallow} of width $N$ and let $L\in\N$. The deep network $g$ with the affine maps~\eqref{eq:relu-T1}--\eqref{eq:relu-Tout} has $L$ hidden layers of width $m=\lceil N/L\rceil+2d+2K$ and satisfies
\[
g(x)=f(x)\qquad\text{for all }x\in\R^d.
\]
\end{theorem}

\begin{proof}
We prove by induction over $\ell\in[L]$ the invariant
\begin{equation}\label{eq:relu-invariant}
h_\ell=\big(x^{+},\ x^{-},\ u_\ell(x),\ \sigma(S_\ell(x)),\ \sigma(-S_\ell(x))\big).
\end{equation}

\emph{Step 1 (base case $\ell=1$).} By~\eqref{eq:relu-T1}, $T_1(x)=(x,\,-x,\,W_1x+b_1,\,0,\,0)$. Applying $\sigma$ entrywise gives $(x^{+},x^{-},u_1(x),0,0)$. Since $S_1=0$ and $\sigma(0)=0$, the last two groups equal $\sigma(\pm S_1)$, so~\eqref{eq:relu-invariant} holds for $\ell=1$.

\emph{Step 2 (inductive step $\ell-1\to\ell$, $2\le\ell\le L$).} Assume~\eqref{eq:relu-invariant} for $\ell-1$. We evaluate $M_\ell h_{\ell-1}+\beta_\ell$ group by group using~\eqref{eq:relu-Tl}.
\begin{itemize}
\item \emph{Carry channels.} The first two groups of $T_\ell(h_{\ell-1})$ are $x^{+}$ and $x^{-}$. They are non-negative, so by Lemma~\ref{lem:relu-id}(ii) the activation leaves them unchanged.
\item \emph{Block channels.} The third group is $W_\ell x^{+}-W_\ell x^{-}+b_\ell=W_\ell(x^{+}-x^{-})+b_\ell=W_\ell x+b_\ell$ by Lemma~\ref{lem:relu-id}(i). After the activation this is $u_\ell(x)$.
\item \emph{Accumulator channels.} The fourth group is $A_{\ell-1}u_{\ell-1}+\sigma(S_{\ell-1})-\sigma(-S_{\ell-1})=A_{\ell-1}u_{\ell-1}+S_{\ell-1}=S_\ell$, again by Lemma~\ref{lem:relu-id}(i) and Lemma~\ref{lem:block}. The fifth group equals $-S_\ell$ by the same computation with all signs reversed. After the activation these groups are $\sigma(S_\ell)$ and $\sigma(-S_\ell)$.
\end{itemize}
Hence~\eqref{eq:relu-invariant} holds for $\ell$.

\emph{Step 3 (read-out).} By~\eqref{eq:relu-Tout} and the invariant for $\ell=L$,
\[
g(x)=A_Lu_L(x)+\sigma(S_L(x))-\sigma(-S_L(x))+c=A_Lu_L(x)+S_L(x)+c=f(x),
\]
where we used Lemma~\ref{lem:relu-id}(i) and Lemma~\ref{lem:block}. Since no step restricted $x$, the identity holds on all of~$\R^d$.
\end{proof}

\begin{corollary}[Width--depth trade-off]\label{cor:tradeoff}
The deep network of Theorem~\ref{thm:relu-ff} is strictly narrower than the shallow network if and only if $\lceil N/L\rceil+2(d+K)<N$. For $L=2$ and even~$N$ this means $N>4(d+K)$. Conversely, for a target width $m>2(d+K)$ it suffices to choose
\[
L\ \ge\ \Big\lceil \frac{N}{m-2d-2K}\Big\rceil .
\]
\end{corollary}
\begin{proof}
The first claim restates $m<N$. For the second, $L\ge N/(m-2d-2K)$ implies $\lceil N/L\rceil\le m-2d-2K$, hence $\lceil N/L\rceil+2d+2K\le m$.
\end{proof}

\begin{proposition}[Parameter count]\label{prop:params}
Let $n=N/L$ be an integer. The deep network of Theorem~\ref{thm:relu-ff} has $(2N-n)(d+K)+2L(d+2K)-2K$ non-zero weights (biases excluded), compared to $N(d+K)$ weights of the shallow network. Counted densely, it has $dm+(L-1)m^2+mK$ weights.
\end{proposition}
\begin{proof}
We count the non-zero entries of~\eqref{eq:relu-T1}--\eqref{eq:relu-Tout}. The matrix $M_1$ has $2d+nd$ non-zero entries. Each $M_\ell$ with $2\le\ell\le L$ has $2d$ (carry) $+\,2nd$ (block) $+\,2nK$ ($\pm A_{\ell-1}$) $+\,4K$ (accumulator copy) non-zero entries. The matrix $M_{L+1}$ has $nK+2K$. Summing,
\[
2d+nd+(L-1)(2d+2nd+2nK+4K)+nK+2K=(2N-n)(d+K)+2L(d+2K)-2K,
\]
where we used $nL=N$. The dense count follows from the matrix shapes.
\end{proof}

The serialization is therefore a reparameterization and not a compression. The number of non-zero weights roughly doubles, because every block reads both $x^{+}$ and $x^{-}$ and writes to both $s^{+}$ and $s^{-}$. Remark~\ref{rem:bounded} removes this factor on bounded domains.

\begin{remark}[Bounded domains: width $n+d+K$]\label{rem:bounded}
If $\Kset\subseteq[-R,R]^d$, the sign splitting can be replaced by a shift. Let $R_S\ge\sup_{x\in\Kset}\max_{\ell}\ninf{S_\ell(x)}$. Store $x+R\one\ge0$ and $S_\ell+R_S\one\ge0$, which the ReLU leaves unchanged by Lemma~\ref{lem:relu-id}(ii). Block $\ell$ is computed as $W_\ell(x+R\one)+(b_\ell-RW_\ell\one)$, and the accumulator update $(S_\ell+R_S\one)+A_\ell u_\ell=S_{\ell+1}+R_S\one\ge0$ needs no correction. The read-out subtracts $R_S\one$. This gives an exact serialization on $\Kset$ of width $n+d+K$ with $N(d+K)+\mathcal{O}(L(d+K))$ non-zero weights. The price is that exactness now holds only on $\Kset$.
\end{remark}

\begin{remark}[Relation to prior constructions]\label{rem:prior}
For $n=1$ and $K=1$, Theorem~\ref{thm:relu-ff} gives width $2d+3$ and depth $N+1$, which is essentially the base case (Lemma~C.1) of Vardi et al.~\cite{vardi2022width}: width $2d+2$ and depth $n+2$ for a two-layer network of width~$n$. The register model of Kidger and Lyons~\cite{kidger2020deepnarrow} uses the same principle of dedicated input-recording neurons. Theorem~\ref{thm:relu-ff} interpolates continuously between the shallow network ($L=1$) and the narrowest serialization ($n=1$).
\end{remark}

\section{Limits of serialization}\label{sec:limits}

We now show that the two ingredients of the trade-off are necessary: width cannot be reduced without depth, and no depth compensates for a width below the input dimension.

\begin{proposition}[Depth is necessary]\label{prop:depth-necessary}
Let $d=K=1$ and $\sigma$ be the ReLU. For every $N\in\N$ there is a shallow network of width $N$ that is not equal to any shallow ReLU network of width $m<N$.
\end{proposition}
\begin{proof}
Let $t_1<\dots<t_N$ and $f(x)=\sum_{i=1}^N\sigma(x-t_i)$. On each interval between consecutive $t_i$ the function $f$ is affine, and at $t_i$ its slope increases by exactly~$1$. Hence $f$ has exactly $N$ breakpoints. A shallow network $\tilde f(x)=\sum_{i=1}^m\tilde a_i\sigma(\tilde w_ix+\tilde b_i)+\tilde c$ is piecewise affine, and each summand with $\tilde w_i\ne0$ contributes at most one breakpoint at $-\tilde b_i/\tilde w_i$, while summands with $\tilde w_i=0$ are constant. Thus $\tilde f$ has at most $m<N$ breakpoints and $\tilde f\neq f$.
\end{proof}

\begin{proposition}[Width cannot fall below the input dimension]\label{prop:min-width}
Let $g$ be a deep network (Definition~\ref{def:deep}, arbitrary activation and depth) whose first hidden layer has width $m_1<d$. Then there is $v\in\R^d\setminus\{0\}$ with $g(x+tv)=g(x)$ for all $x\in\R^d$, $t\in\R$. Consequently, for every $f:\R^d\to\R^K$ and every $\Kset\subseteq\R^d$,
\begin{equation}\label{eq:min-width-bound}
\sup_{x\in\Kset}\ninf{f(x)-g(x)}\ \ge\ \tfrac12\sup\Big\{\ninf{f(x+tv)-f(x)}:\ x,\,x+tv\in\Kset\Big\}.
\end{equation}
\end{proposition}
\begin{proof}
Since $M_1\in\R^{m_1\times d}$ with $m_1<d$, the kernel of $M_1$ is non-trivial. Choose $v\neq0$ with $M_1v=0$. Then $T_1(x+tv)=T_1(x)$, so all subsequent layers, and hence $g$, agree at $x$ and $x+tv$. For $x,x+tv\in\Kset$, the triangle inequality gives
\[
\ninf{f(x+tv)-f(x)}\le\ninf{f(x+tv)-g(x+tv)}+\ninf{g(x)-f(x)}\le2\sup_{\Kset}\ninf{f-g}. \qedhere
\]
\end{proof}

The right-hand side of~\eqref{eq:min-width-bound} is strictly positive unless $f$ is constant along $v$ on $\Kset$. A typical trained network is not invariant along any direction, so no width $m_1<d$ admits an $\varepsilon$-serialization for small~$\varepsilon$, whatever the depth. Sharper statements are known: ReLU networks of width at most~$d$ fail to approximate almost all functions~\cite{lu2017width}, the minimal width is $d+1$ for continuous scalar functions~\cite{hanin2017minimal}, and it is exactly $\max\{d_x+1,d_y\}$ for $L^p$ approximation~\cite{park2021minimum}. Our constructions use width $n+2d+2K$, or $n+d+K$ on bounded domains (Remark~\ref{rem:bounded}), which is within a constant factor of these lower bounds when $n$ is small.
\section{Serialization with smooth activations}\label{sec:smooth-ff}

For smooth activations such as $\tanh$, the sigmoid or GELU, neither the identity $\sigma(t)-\sigma(-t)=t$ nor $\sigma(t)=t$ on a half-line is available. We replace the exact carry by a linearization of $\sigma$ around an operating point, an idea also used in~\cite{kidger2020deepnarrow,hwang2023fcnn}, and quantify the resulting error.

\begin{assumption}\label{ass:smooth}
$\sigma\in C^2(\R)$ and there is an \emph{operating point} $a\in\R$ with $\sigma'(a)\neq0$.
\end{assumption}

\begin{assumption}\label{ass:smooth-odd}
In addition to Assumption~\ref{ass:smooth}, $\sigma\in C^3(\R)$ and $\sigma''(a)=0$.
\end{assumption}

For example, $\tanh$ satisfies Assumption~\ref{ass:smooth-odd} with $a=0$, and the sigmoid and GELU satisfy Assumption~\ref{ass:smooth} with $a=0$.

\subsection{Carry map and its error}

\begin{definition}[Carry and decoding maps]\label{def:carry}
For $\delta>0$ define the \emph{encoding} $t\mapsto\sigma(a+\delta t)$, the \emph{decoding} $\dec(p)=\big(p-\sigma(a)\big)/\big(\delta\sigma'(a)\big)$ and the \emph{carry map}
\[
\tau_\delta(t)=\dec\big(\sigma(a+\delta t)\big)=\frac{\sigma(a+\delta t)-\sigma(a)}{\delta\,\sigma'(a)} .
\]
All three act entrywise on vectors. Note that $\dec$ is affine, so it can be absorbed into the next affine layer.
\end{definition}

\begin{lemma}[Carry error]\label{lem:carry}
Let Assumption~\ref{ass:smooth} hold, $B>0$ and $0<\delta\le1/B$. Put $\zeta_2=\max_{|s-a|\le1}|\sigma''(s)|$. Then
\begin{equation}\label{eq:carry-error}
\sup_{|t|\le B}|\tau_\delta(t)-t|\ \le\ \rho(\delta):=\frac{\zeta_2B^2}{2|\sigma'(a)|}\,\delta .
\end{equation}
Under Assumption~\ref{ass:smooth-odd}, with $\zeta_3=\max_{|s-a|\le1}|\sigma'''(s)|$, the sharper bound $\rho(\delta)=\frac{\zeta_3B^3}{6|\sigma'(a)|}\,\delta^2$ holds.
\end{lemma}
\begin{proof}
Fix $|t|\le B$. Then $|\delta t|\le1$. Taylor's theorem with Lagrange remainder gives $\xi$ between $a$ and $a+\delta t$ such that
\[
\sigma(a+\delta t)=\sigma(a)+\sigma'(a)\,\delta t+\tfrac12\sigma''(\xi)\,\delta^2t^2 .
\]
Subtracting $\sigma(a)$ and dividing by $\delta\sigma'(a)$ yields $\tau_\delta(t)-t=\sigma''(\xi)\,\delta t^2/(2\sigma'(a))$. Since $|\xi-a|\le1$, the modulus is at most $\zeta_2B^2\delta/(2|\sigma'(a)|)$. Under Assumption~\ref{ass:smooth-odd} we expand to third order. The quadratic term vanishes because $\sigma''(a)=0$, and $\tau_\delta(t)-t=\sigma'''(\xi)\,\delta^2t^3/(6\sigma'(a))$, which gives the second bound.
\end{proof}

\subsection{Construction}
The hidden state of the smooth deep network has three channel groups,
\begin{equation}\label{eq:smooth-state}
h_\ell=\big(P_\ell,\ U_\ell,\ Q_\ell\big)\in\R^d\times\R^n\times\R^K,\qquad m=d+n+K .
\end{equation}
$P_\ell$ stores the encoded input, $U_\ell$ the current block and $Q_\ell$ the encoded partial sum. We define the affine maps in terms of the decodings $\dec(P_\ell)$ and $\dec(Q_\ell)$. Because $\dec$ is affine, each formula below is an affine function of $h_\ell$, and its explicit matrix form is given in~\eqref{eq:smooth-matrices}.

\emph{First layer:}
\begin{equation}\label{eq:smooth-T1}
T_1(x)=\big(a+\delta x,\ \ W_1x+b_1,\ \ a\one\big).
\end{equation}
\emph{Hidden layers} $\ell=2,\dots,L$, applied to $h_{\ell-1}=(P,U,Q)$:
\begin{equation}\label{eq:smooth-Tl}
T_\ell(h_{\ell-1})=\Big(a+\delta\dec(P),\ \ W_\ell\dec(P)+b_\ell,\ \ a+\delta\big(\dec(Q)+A_{\ell-1}U\big)\Big).
\end{equation}
\emph{Read-out:}
\begin{equation}\label{eq:smooth-Tout}
T_{L+1}(h_L)=\dec(Q_L)+A_LU_L+c .
\end{equation}
Substituting $\dec(p)=(p-\sigma(a))/(\delta\sigma'(a))$, the hidden-layer map~\eqref{eq:smooth-Tl} has the block form
\begin{equation}\label{eq:smooth-matrices}
M_\ell=\begin{pmatrix}
\frac{1}{\sigma'(a)}\Id_d & 0 & 0\\[2pt]
\frac{1}{\delta\sigma'(a)}W_\ell & 0 & 0\\[2pt]
0 & \delta A_{\ell-1} & \frac{1}{\sigma'(a)}\Id_K
\end{pmatrix},\qquad
\beta_\ell=\begin{pmatrix}
\big(a-\frac{\sigma(a)}{\sigma'(a)}\big)\one\\[2pt]
b_\ell-\frac{\sigma(a)}{\delta\sigma'(a)}W_\ell\one\\[2pt]
\big(a-\frac{\sigma(a)}{\sigma'(a)}\big)\one
\end{pmatrix}.
\end{equation}
For $\tanh$ with $a=0$ this simplifies to $P\mapsto\tanh(P)$, $U\mapsto\tanh(\delta^{-1}W_\ell P+b_\ell)$ and $Q\mapsto\tanh(Q+\delta A_{\ell-1}U)$, with read-out $\delta^{-1}Q_L+A_LU_L+c$.

\begin{lemma}[Represented quantities]\label{lem:smooth-represent}
Define recursively
\begin{align}
\hat x_1&=\tau_\delta(x), & \hat x_\ell&=\tau_\delta(\hat x_{\ell-1}),\label{eq:hat-x}\\
\hat u_1&=u_1(x), & \hat u_\ell&=\sigma(W_\ell\hat x_{\ell-1}+b_\ell),\label{eq:hat-u}\\
\hat s_1&=0, & \hat s_\ell&=\tau_\delta(\hat s_{\ell-1}+A_{\ell-1}\hat u_{\ell-1}),\label{eq:hat-s}
\end{align}
for $\ell=2,\dots,L$. Then $\dec(P_\ell)=\hat x_\ell$, $U_\ell=\hat u_\ell$ and $\dec(Q_\ell)=\hat s_\ell$ for all $\ell\in[L]$, and $g(x)=\hat s_L+A_L\hat u_L+c$.
\end{lemma}
\begin{proof}
For $\ell=1$: $P_1=\sigma(a+\delta x)$, so $\dec(P_1)=\tau_\delta(x)=\hat x_1$. Next, $U_1=\sigma(W_1x+b_1)=u_1(x)$, and $Q_1=\sigma(a)\one$, so $\dec(Q_1)=0=\hat s_1$. For the step $\ell-1\to\ell$, by~\eqref{eq:smooth-Tl} and the induction hypothesis, $P_\ell=\sigma(a+\delta\hat x_{\ell-1})$ and hence $\dec(P_\ell)=\tau_\delta(\hat x_{\ell-1})=\hat x_\ell$. Likewise $U_\ell=\sigma(W_\ell\hat x_{\ell-1}+b_\ell)=\hat u_\ell$, and $Q_\ell=\sigma\big(a+\delta(\hat s_{\ell-1}+A_{\ell-1}\hat u_{\ell-1})\big)$, so $\dec(Q_\ell)=\hat s_\ell$. The read-out formula follows from~\eqref{eq:smooth-Tout}.
\end{proof}

Comparing~\eqref{eq:hat-x}--\eqref{eq:hat-s} with the exact quantities $x$, $u_\ell(x)$ and $S_\ell(x)$ of Lemma~\ref{lem:block} shows that the smooth network differs from the shallow one only through the carry errors $\tau_\delta(t)-t$. It remains to control how these errors propagate.

\subsection{Error propagation}

\begin{theorem}[$\varepsilon$--$\delta$ serialization, smooth activation]\label{thm:smooth-ff}
Let Assumption~\ref{ass:smooth} hold, let $f$ be a shallow network~\eqref{eq:shallow} with activation $\sigma$, $L\in\N$, and let $\Kset\subseteq\{x:\ninf{x}\le R\}$ be compact. Define the constants
\begin{align*}
\omega&=\max_j\ninf{W_j}, \qquad \alpha=\max_j\ninf{A_j}, \qquad B_S=\sup_{x\in\Kset}\max_{\ell\in[L]}\ninf{S_\ell(x)},\\
B&=\max\{R,B_S\}+1, \qquad I=\big[-\omega(R+1)-\textstyle\max_j\ninf{b_j},\ \omega(R+1)+\max_j\ninf{b_j}\big],\\
\Lambda&=\max_{t\in I}|\sigma'(t)|, \qquad \Gamma_L=(L-1)\Big(1+\frac{\alpha\Lambda\omega L}{2}\Big),
\end{align*}
and let $\rho(\delta)$ be as in Lemma~\ref{lem:carry}. If $\delta\le1/B$ and $\Gamma_L\rho(\delta)\le1$, then the deep network $g_\delta$ of width $m=\lceil N/L\rceil+d+K$ defined by~\eqref{eq:smooth-T1}--\eqref{eq:smooth-Tout} satisfies
\begin{equation}\label{eq:smooth-bound}
\sup_{x\in\Kset}\ninf{g_\delta(x)-f(x)}\ \le\ \Gamma_L\,\rho(\delta).
\end{equation}
In particular, for every $\varepsilon>0$ there is $\delta_0>0$ such that $g_\delta$ is an $\varepsilon$-serialization of $f$ on $\Kset$ for all $0<\delta\le\delta_0$. Under Assumption~\ref{ass:smooth} the error is $\mathcal{O}(L^2\delta)$, and under Assumption~\ref{ass:smooth-odd} it is $\mathcal{O}(L^2\delta^2)$.
\end{theorem}

\begin{proof}
Fix $x\in\Kset$ and abbreviate $\rho=\rho(\delta)$. We introduce the errors
\[
e_\ell=\ninf{\hat x_\ell-x},\qquad \eta_\ell=\ninf{\hat u_\ell-u_\ell(x)},\qquad r_\ell=\ninf{\hat s_\ell-S_\ell(x)} .
\]
\emph{Step 1 (carried input).} We claim $e_\ell\le\ell\rho$ for $\ell\le L-1$. For $\ell=1$, $\ninf{x}\le R\le B$, so Lemma~\ref{lem:carry} gives $e_1\le\rho$. If $e_{\ell-1}\le(\ell-1)\rho\le\Gamma_L\rho\le1$, then $\ninf{\hat x_{\ell-1}}\le R+1\le B$, and
\[
e_\ell\le\ninf{\tau_\delta(\hat x_{\ell-1})-\hat x_{\ell-1}}+\ninf{\hat x_{\ell-1}-x}\le\rho+e_{\ell-1}\le\ell\rho .
\]
(We used $\ell-1\le L-1\le\Gamma_L$.)

\emph{Step 2 (blocks).} $\eta_1=0$. For $\ell\ge2$, both $W_\ell\hat x_{\ell-1}+b_\ell$ and $W_\ell x+b_\ell$ lie in $I^n$ because $\ninf{\hat x_{\ell-1}}\le R+1$. By the mean value theorem, $\sigma$ is $\Lambda$-Lipschitz on $I$, and therefore
\[
\eta_\ell\le\Lambda\ninf{W_\ell(\hat x_{\ell-1}-x)}\le\Lambda\omega\,e_{\ell-1}\le\Lambda\omega(\ell-1)\rho .
\]

\emph{Step 3 (accumulator).} $r_1=0$. Let $t_{\ell}=\hat s_{\ell}+A_{\ell}\hat u_{\ell}$, whose exact counterpart is $S_{\ell+1}=S_\ell+A_\ell u_\ell$ (Lemma~\ref{lem:block}). Then
\[
\ninf{t_\ell-S_{\ell+1}}\le r_\ell+\alpha\eta_\ell .
\]
We show inductively that $r_\ell+\alpha\eta_\ell\le\Gamma_L\rho\le1$ (see Step~4). Then $\ninf{t_\ell}\le B_S+1\le B$, and Lemma~\ref{lem:carry} yields
\[
r_{\ell+1}=\ninf{\tau_\delta(t_\ell)-S_{\ell+1}}\le\ninf{\tau_\delta(t_\ell)-t_\ell}+\ninf{t_\ell-S_{\ell+1}}\le\rho+r_\ell+\alpha\eta_\ell .
\]
Unrolling gives $r_\ell\le\sum_{j=1}^{\ell-1}(\alpha\eta_j+\rho)$.

\emph{Step 4 (output and bookkeeping).} By Lemma~\ref{lem:smooth-represent} and Lemma~\ref{lem:block},
\[
g_\delta(x)-f(x)=(\hat s_L-S_L)+A_L(\hat u_L-u_L),
\]
hence
\[
\ninf{g_\delta(x)-f(x)}\le r_L+\alpha\eta_L\le\sum_{j=1}^{L}\alpha\eta_j+(L-1)\rho\le\alpha\Lambda\omega\rho\sum_{j=1}^{L}(j-1)+(L-1)\rho=\Gamma_L\rho .
\]
The partial sums $r_\ell+\alpha\eta_\ell$ used in Step~3 are bounded by the same monotone sum and hence by $\Gamma_L\rho\le1$, which closes the induction. The last claim of the theorem follows by choosing $\delta_0=\min\{1/B,\ \rho^{-1}(\min\{\varepsilon,1\}/\Gamma_L)\}$, where $\rho^{-1}$ is the inverse of the increasing function $\delta\mapsto\rho(\delta)$.
\end{proof}

\begin{corollary}[Preservation of predictions]\label{cor:margin}
Let $\mathcal{D}\subset\Kset$ be finite, and let $\gamma=\min_{x\in\mathcal{D}}\big(f_{(1)}(x)-f_{(2)}(x)\big)>0$ be the smallest logit margin, where $f_{(1)}\ge f_{(2)}$ are the two largest entries of $f(x)$. If $\Gamma_L\rho(\delta)<\gamma/2$, then $\arg\max_kg_\delta(x)_k=\arg\max_kf(x)_k$ for all $x\in\mathcal{D}$. In particular, the accuracy of $g_\delta$ on $\mathcal{D}$ equals that of $f$.
\end{corollary}
\begin{proof}
Each entry of $g_\delta(x)$ differs from the corresponding entry of $f(x)$ by less than $\gamma/2$. The top entry of $f(x)$ can therefore decrease by less than $\gamma/2$, and every other entry can increase by less than $\gamma/2$. Since the initial gap is at least $\gamma$, the order of the top entry is preserved.
\end{proof}

\begin{remark}[Numerical conditioning]\label{rem:conditioning}
The weights in~\eqref{eq:smooth-matrices} scale like $1/\delta$, so floating-point rounding with unit roundoff $u$ contributes an error of order $u/\delta$. This term competes with the truncation error $\rho(\delta)$. Balancing $\delta^2$ against $u/\delta$ under Assumption~\ref{ass:smooth-odd} suggests $\delta\sim u^{1/3}$, i.e.\ $\delta\approx4\cdot10^{-3}$ in single precision. In our experiments we use double precision, where $\delta=10^{-3}$ is far from this limit.
\end{remark}

\begin{remark}[Dependence on $L$]
The factor $L^2$ in $\Gamma_L$ arises because the input is carried through up to $L-1$ lossy layers, and the block error of layer $\ell$ grows linearly in $\ell$. A carry with $\delta$ chosen layer-dependently, or a re-encoding of the input from a fresh copy, could reduce this to $\mathcal{O}(L)$. We do not pursue this here.
\end{remark}
\section{Exact serialization of ReLU convolutional networks}\label{sec:relu-cnn}

In a convolutional network the role of the width is played by the number of \emph{channels}. Every hidden unit of Section~\ref{sec:relu-ff} becomes a channel, and every matrix becomes a convolution kernel. Two new aspects must be handled: identity maps must be realized by convolutions, and the zero padding at the image boundary must be compatible with the encodings used for carrying and accumulating.

\subsection{Convolutional setting}

Let $\Grid=\{0,\dots,H_1-1\}\times\{0,\dots,H_2-1\}$ be the pixel grid. A feature map with $C$ channels is an element $z\in\R^{C\times\Grid}$ with entries $z_c[p]$, and $\ninf{z}=\max_{c,p}|z_c[p]|$. The \emph{zero extension} $\Ext:\R^{C\times\Grid}\to\R^{C\times\Z^2}$ sets $(\Ext z)_c[p]=z_c[p]$ for $p\in\Grid$ and $0$ otherwise. For odd $r$ let $\Omega_r=\{-\frac{r-1}{2},\dots,\frac{r-1}{2}\}^2$. A kernel $V\in\R^{O\times C\times\Omega_r}$ defines the \emph{same-padded convolution}
\begin{equation}\label{eq:conv}
(V\conv z)_o[p]=\sum_{c=1}^{C}\sum_{q\in\Omega_r}V_{o,c}[q]\,(\Ext z)_c[p+q],\qquad p\in\Grid,\ o\in[O].
\end{equation}
Biases $\beta\in\R^O$ are added at every pixel. We use the norm $\ninf{V}=\max_o\sum_{c,q}|V_{o,c}[q]|$. For $1\times1$ kernels it coincides with the matrix norm of Section~\ref{sec:prelim}, and $\ninf{V\conv z}\le\ninf{V}\ninf{z}$ because $\ninf{\Ext z}=\ninf{z}$.

\begin{definition}[Dirac kernel]\label{def:dirac}
For a matrix $M\in\R^{O\times C}$ and odd $\kappa$, the \emph{Dirac kernel} $\Dirac{M}\in\R^{O\times C\times\Omega_\kappa}$ is defined by $\Dirac{M}_{o,c}[q]=M_{oc}$ if $q=0$ and $0$ otherwise.
\end{definition}

\begin{definition}[Shallow CNN]\label{def:shallow-cnn}
A \emph{shallow CNN} with $N$ channels maps $x\in\R^{C\times\Grid}$ to
\begin{equation}\label{eq:shallow-cnn}
f(x)=\Read\big(A\conv\sigma(W\conv x+b)\big)+c,\qquad W\in\R^{N\times C\times\Omega_r},\ A\in\R^{K\times N\times\Omega_{r'}},\ b\in\R^N,\ c\in\R^K,
\end{equation}
where the \emph{read-out} $\Read$ is either the identity (dense prediction, $f(x)\in\R^{K\times\Grid}$) or global average pooling $\GAP(z)_k=|\Grid|^{-1}\sum_{p}z_k[p]$ (classification, $f(x)\in\R^K$). The bias $c$ is added at every pixel or to the pooled vector, respectively. A \emph{deep CNN} is defined as in~\eqref{eq:deep}, with the affine maps $T_\ell$ replaced by convolutions plus biases and $\Read$ applied after $T_{L+1}$.
\end{definition}

We partition the channels into blocks $W_j\in\R^{n\times C\times\Omega_r}$, $b_j\in\R^n$ and $A_j\in\R^{K\times n\times\Omega_{r'}}$ exactly as in~\eqref{eq:blocks}, and set
\begin{equation}\label{eq:cnn-blocks}
u_j=\sigma(W_j\conv x+b_j)\in\R^{n\times\Grid},\qquad S_\ell=\sum_{j<\ell}A_j\conv u_j\in\R^{K\times\Grid}.
\end{equation}

\begin{lemma}[Convolution calculus]\label{lem:conv}
Let $z\in\R^{C\times\Grid}$.
\begin{enumerate}
\item[(i)] \emph{Dirac identity:} $(\Dirac{M}\conv z)[p]=M\,z[p]$ for all $p\in\Grid$. In particular $\Dirac{\Id_C}\conv z=z$.
\item[(ii)] \emph{Linearity and channel blocks:} $V\conv z$ is linear in $V$ and in $z$. If $z=(z_1;\dots;z_L)$ is split into channel groups and $V=(V_1\ \cdots\ V_L)$ accordingly, then $V\conv z=\sum_jV_j\conv z_j$. Stacking kernels along the output dimension stacks the outputs.
\item[(iii)] \emph{Kernel embedding:} padding a kernel on $\Omega_r$ with zeros to $\Omega_\kappa$, $\kappa\ge r$, does not change~\eqref{eq:conv}.
\item[(iv)] \emph{Padding and decoding:} $\Ext$ is linear. Hence for every channel-wise \emph{linear} map $\lambda$ (e.g.\ $(z^{+},z^{-})\mapsto z^{+}-z^{-}$) we have $\Ext(\lambda z)=\lambda\,\Ext z$. For a channel-wise \emph{affine} map $z\mapsto\lambda z+\nu$ with $\nu\neq0$ this fails outside~$\Grid$, because $\Ext(\lambda z+\nu)=\lambda\Ext z+\nu\ind_\Grid$.
\end{enumerate}
\end{lemma}
\begin{proof}
(i) In~\eqref{eq:conv} only $q=0$ contributes, and $(\Ext z)[p]=z[p]$ for $p\in\Grid$. (ii) The sum in~\eqref{eq:conv} is bilinear and runs over channels, so it can be split according to channel groups. (iii) The additional taps have zero weight. (iv) Both sides vanish outside $\Grid$ in the linear case and agree on $\Grid$. In the affine case the constant $\nu$ is present on $\Grid$ but absent outside.
\end{proof}

Part~(iv) is the crucial observation for convolutional networks. A carry is compatible with zero padding precisely when its decoding is linear. This is the case for the ReLU encoding $z\mapsto(z^{+},z^{-})$, but not for the smooth encoding of Section~\ref{sec:smooth-ff}, whose decoding has the offset $-\sigma(a)/(\delta\sigma'(a))$. Section~\ref{sec:smooth-cnn} returns to this point.

\subsection{Main result for ReLU CNNs}

\begin{theorem}[Exact block serialization, ReLU CNN]\label{thm:relu-cnn}
Let $\sigma$ be the ReLU and $f$ a shallow CNN~\eqref{eq:shallow-cnn} with stride~$1$ and zero padding. Let $L\in\N$, $n=\lceil N/L\rceil$ and $\kappa=\max\{r,r'\}$. Consider the deep CNN with state
\[
h_\ell=\big(x^{+},\,x^{-},\,u_\ell,\,s^{+}_\ell,\,s^{-}_\ell\big)\in\R^{(2C+n+2K)\times\Grid},\qquad s^{\pm}_\ell=\sigma(\pm S_\ell),
\]
and $\kappa\times\kappa$ convolutions
\begin{align}
\mathcal{V}_1&=\begin{pmatrix}\Dirac{\Id_C}\\-\Dirac{\Id_C}\\W_1\\0\\0\end{pmatrix},&
\mathcal{V}_\ell&=\begin{pmatrix}
\Dirac{\Id_C}&0&0&0&0\\
0&\Dirac{\Id_C}&0&0&0\\
W_\ell&-W_\ell&0&0&0\\
0&0&A_{\ell-1}&\Dirac{\Id_K}&-\Dirac{\Id_K}\\
0&0&-A_{\ell-1}&-\Dirac{\Id_K}&\Dirac{\Id_K}
\end{pmatrix},\label{eq:cnn-kernels}
\end{align}
with biases $(0,0,b_\ell,0,0)$ for $\ell\in[L]$, and read-out $g(x)=\Read\big(\mathcal{V}_{L+1}\conv h_L\big)+c$ with $\mathcal{V}_{L+1}=\big(0\ \ 0\ \ A_L\ \ \Dirac{\Id_K}\ \ -\Dirac{\Id_K}\big)$. All kernels are embedded into $\Omega_\kappa$ by Lemma~\ref{lem:conv}(iii). Then $g(x)=f(x)$ for all $x\in\R^{C\times\Grid}$. The deep CNN has $L$ hidden layers with $2C+n+2K$ channels each.
\end{theorem}

\begin{proof}
The proof follows that of Theorem~\ref{thm:relu-ff}, with matrices replaced by kernels. We verify the invariant $h_\ell=(x^{+},x^{-},u_\ell,\sigma(S_\ell),\sigma(-S_\ell))$ pixel by pixel.

\emph{Step 1 (base case).} By Lemma~\ref{lem:conv}(i), $\pm\Dirac{\Id_C}\conv x=\pm x$, and the third output group is $W_1\conv x+b_1$. After the ReLU we obtain $(x^{+},x^{-},u_1,0,0)$, and $S_1=0$.

\emph{Step 2 (inductive step).} Assume the invariant for $\ell-1$.
\begin{itemize}
\item \emph{Carry.} $\Dirac{\Id_C}\conv x^{\pm}=x^{\pm}\ge0$ by Lemma~\ref{lem:conv}(i), so the ReLU leaves these channels unchanged.
\item \emph{Block.} By Lemma~\ref{lem:conv}(ii) and~(iv), $W_\ell\conv x^{+}-W_\ell\conv x^{-}=W_\ell\conv(x^{+}-x^{-})=W_\ell\conv x$. The zero extension of the stored maps $x^{\pm}$ decodes to the zero extension of $x$, so the computation agrees with the shallow network also at boundary pixels. Adding $b_\ell$ and applying $\sigma$ gives $u_\ell$.
\item \emph{Accumulator.} By Lemma~\ref{lem:conv}(i),(ii), the fourth group equals $A_{\ell-1}\conv u_{\ell-1}+s^{+}_{\ell-1}-s^{-}_{\ell-1}=A_{\ell-1}\conv u_{\ell-1}+S_{\ell-1}=S_\ell$. The stored map $u_{\ell-1}$ is zero-extended exactly as $u_{\ell-1}$ is in the shallow network, so the $r'\times r'$ convolution with $A_{\ell-1}$ produces identical values. The fifth group equals $-S_\ell$, and the ReLU yields $\sigma(\pm S_\ell)$.
\end{itemize}

\emph{Step 3 (read-out).} $\mathcal{V}_{L+1}\conv h_L=A_L\conv u_L+S_L=\sum_{j=1}^{L}A_j\conv u_j=A\conv\sigma(W\conv x+b)$ by Lemma~\ref{lem:conv}(ii). Applying $\Read$ and adding $c$ gives $f(x)$.
\end{proof}

\begin{remark}[Equivariance and padding variants]
All layers of the deep CNN are convolutions, so it inherits the translation behaviour of~$f$. With circular instead of zero padding, Theorem~\ref{thm:relu-cnn} holds verbatim, because the periodic extension commutes with every channel-wise affine map. This fact becomes important in Remark~\ref{rem:circular}.
\end{remark}

\subsection{Extensions to common CNN building blocks}\label{sec:cnn-ext}

\paragraph{Batch normalization and pooling.}
Batch normalization~\cite{ioffe2015batchnorm} in inference mode is a channel-wise affine map and can be folded into the preceding convolution and bias. Global average pooling is linear and commutes with sums,
\[
\GAP\Big(\sum_jA_j\conv u_j\Big)=\sum_j\GAP(A_j\conv u_j),
\]
which is why it appears only in the read-out. Average pooling with stride $s$ is a strided depth-wise convolution and is covered by Proposition~\ref{prop:stride}.

\paragraph{Strided convolutions.}
A stride $s>1$ in the first convolution produces block maps $u_j$ on a coarser grid than the input. The carry channels and the block channels would then live on different grids. We resolve this with the space-to-depth rearrangement (also known as pixel unshuffle, the inverse of the sub-pixel shuffle of~\cite{shi2016subpixel}).

\begin{proposition}[Strided convolutions via space-to-depth]\label{prop:stride}
Let $s\in\N$ divide $H_1$ and $H_2$, let $\Grid_s=\{0,\dots,\frac{H_1}{s}-1\}\times\{0,\dots,\frac{H_2}{s}-1\}$, and define the strided convolution $(W\conv_sx)_o[P]=\sum_{c,q}W_{o,c}[q](\Ext x)_c[sP+q]$ for $P\in\Grid_s$. Let $\Sd_s:\R^{C\times\Grid}\to\R^{Cs^2\times\Grid_s}$, $(\Sd_sx)_{(c,\varphi)}[P]=x_c[sP+\varphi]$ for $\varphi\in\{0,\dots,s-1\}^2$. Then
\[
W\conv_sx=\widetilde W\conv\Sd_sx,\qquad \widetilde W_{o,(c,\varphi)}[Q]=\begin{cases}W_{o,c}[sQ+\varphi]&\text{if }sQ+\varphi\in\Omega_r,\\0&\text{otherwise},\end{cases}
\]
with a stride-$1$ kernel $\widetilde W$ on $\Omega_{r_s}$, $r_s=2\lceil\frac{r-1}{2s}\rceil+1$. Consequently, a shallow CNN whose first convolution has stride $s$ admits an exact serialization (ReLU) with $n+2Cs^2+2K$ channels. The first layer of the deep CNN has stride~$s$ and all other layers have stride~$1$.
\end{proposition}
\begin{proof}
Every $q\in\Omega_r$ has a unique representation $q=sQ+\varphi$ with $\varphi\in\{0,\dots,s-1\}^2$ (componentwise division with remainder), and then $|Q_i|\le\lceil\frac{r-1}{2s}\rceil$, so $Q\in\Omega_{r_s}$. Substituting gives $(\Ext x)_c[sP+q]=(\Ext x)_c[s(P+Q)+\varphi]$. Since $s$ divides $H_i$, the pixel $s(P+Q)+\varphi$ lies in $\Grid$ if and only if $P+Q\in\Grid_s$. Hence this value equals $(\Ext\,\Sd_sx)_{(c,\varphi)}[P+Q]$, and zero padding is respected. Summing over $(c,\varphi,Q)$ proves the identity. The shallow CNN is thus a stride-$1$ shallow CNN in the input $\Sd_sx$ with $Cs^2$ channels and kernel size $r_s$. Theorem~\ref{thm:relu-cnn} applies to it. Its first layer computes $\pm\Sd_sx$ and $\widetilde W_1\conv\Sd_sx=W_1\conv_sx$, both of which are stride-$s$ convolutions of $x$ (the former with one-hot $s\times s$ kernels).
\end{proof}

\paragraph{Inverted residual blocks.}
The inverted residual block of MobileNetV2~\cite{sandler2018mobilenetv2} expands $C$ channels to $N\gg C$ channels with a $1\times1$ convolution~$E$, applies a depth-wise $r\times r$ convolution~$D$ and projects back to $C$ channels with a $1\times1$ convolution~$P$, followed by a residual connection~\cite{he2016resnet}. It is therefore a two-stage shallow-and-wide structure. We consider the ReLU variant
\begin{equation}\label{eq:irb}
f(x)=x+P\conv\sigma\big(D\conv_{\mathrm{dw}}\sigma(E\conv x+b_E)+b_D\big)+b_P,
\end{equation}
where $\conv_{\mathrm{dw}}$ denotes depth-wise convolution (channel $i$ only reads channel $i$).

\begin{proposition}[Pipelined serialization of inverted residual blocks]\label{prop:irb}
Partition the $N$ expanded channels into $L$ blocks $(E_j,b_{E,j},D_j,b_{D,j},P_j)$ of size $n$ and set $e_j=\sigma(E_j\conv x+b_{E,j})$, $z_j=\sigma(D_j\conv_{\mathrm{dw}}e_j+b_{D,j})$, $z_0=0$, $e_{L+1}=0$. Then~\eqref{eq:irb} is computed exactly by a deep ReLU CNN with $L+1$ hidden layers and $4C+2n$ channels, whose state after layer $\ell$ is
\[
h_\ell=\big(x^{+},\,x^{-},\,e_\ell,\,z_{\ell-1},\,\sigma(S_\ell),\,\sigma(-S_\ell)\big),\qquad S_\ell=x+b_P+\sum_{j\le\ell-2}P_j\conv z_j .
\]
\end{proposition}
\begin{proof}
Depth-wise convolutions act channel by channel, so the partition into blocks is compatible with $D$: the depth-wise convolution of the full expansion is the concatenation of $D_j\conv_{\mathrm{dw}}e_j$. Layer~$1$ computes $\pm x$, $e_1$ and $\pm(x+b_P)$ from $x$ (Dirac kernels and $E_1$), and sets $z_0=0$. Layer $\ell+1$ reads $h_\ell$ and computes, simultaneously: $x^{\pm}$ by Dirac kernels; $e_{\ell+1}$ from $x^{+}-x^{-}$ with the kernel $E_{\ell+1}$; $z_\ell$ from $e_\ell$ with the depth-wise kernel $D_\ell$; and $S_{\ell+1}=S_\ell+P_{\ell-1}\conv z_{\ell-1}$ from the accumulator and $z_{\ell-1}$. These are exactly the steps of Theorem~\ref{thm:relu-cnn}, with a pipeline of depth two: block $\ell$ is expanded in layer $\ell$, filtered in layer $\ell+1$ and projected into the accumulator in layer $\ell+2$, or in the read-out for $\ell=L$. The read-out returns $S_{L+1}+P_L\conv z_L=x+b_P+\sum_{j\le L}P_j\conv z_j=f(x)$.
\end{proof}

The original MobileNetV2 uses $\mathrm{ReLU6}(t)=\min\{\max\{t,0\},6\}=\sigma(t)-\sigma(t-6)$. Each $\mathrm{ReLU6}$ unit is a linear combination of two ReLU units, so Proposition~\ref{prop:irb} applies with $2n$ instead of $n$ channels for each of $e_\ell$ and $z_{\ell-1}$. DepthShrinker~\cite{fu2022depthshrinker} collapses the same blocks in the opposite direction (wide~$\to$~dense) at the cost of changing the function. Proposition~\ref{prop:irb} is an exact transformation in the direction wide~$\to$~deep.

\paragraph{Max pooling (sketch).}
Max pooling acts channel-wise and is therefore compatible with the block partition. Using $\max\{\alpha,\beta\}=\alpha+\sigma(\beta-\alpha)$ for $\alpha\ge0$ (block outputs are non-negative), the maximum over an $r_p\times r_p$ window can be computed by a ReLU subnetwork of depth $\lceil\log_2r_p^2\rceil$, after a space-to-depth rearrangement that places the window entries in separate channels. This increases the depth by a constant per block and the channel count by a factor of order $r_p^2$ for the affected block.
\section{Serialization of convolutional networks with smooth activations}\label{sec:smooth-cnn}

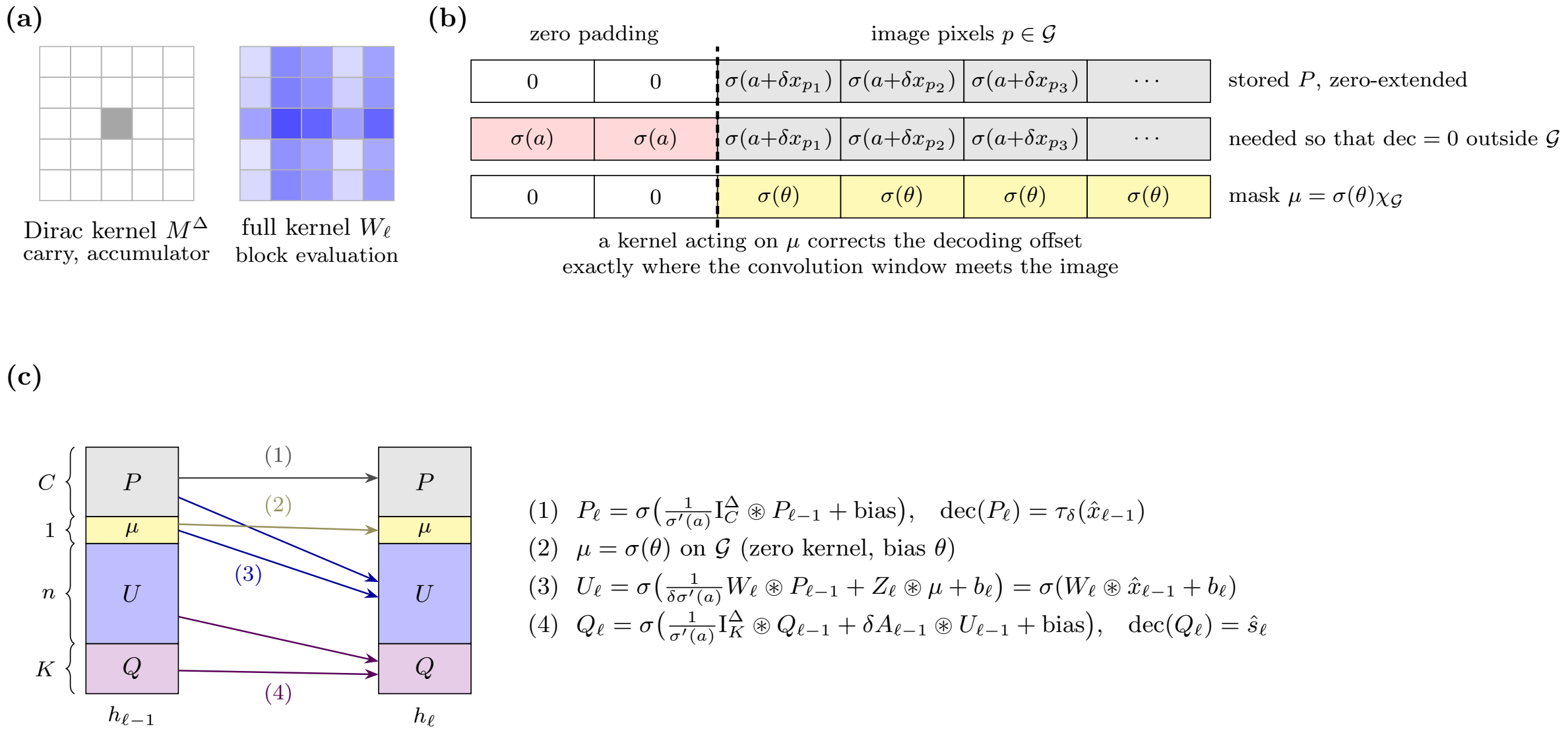
\begin{figure}[t]
\centering
\resizebox{\textwidth}{!}{%
\begin{tikzpicture}[x=1cm,y=1cm,font=\footnotesize,
  arr/.style={-{Stealth[length=1.8mm]},semithick},
  px/.style={draw,minimum width=1.6cm,minimum height=0.55cm,inner sep=1pt,font=\scriptsize}]
  \node[font=\small\bfseries] at (-0.2,4.55) {(a)};
  \foreach \i in {0,...,4}{\foreach \j in {0,...,4}{
     \draw[gray!60] (\i*0.4,\j*0.4+2.2) rectangle ++(0.4,0.4);}}
  \fill[gray!70] (0.8,3.0) rectangle ++(0.4,0.4);
  \draw[gray!60] (0.8,3.0) rectangle ++(0.4,0.4);
  \node at (1.0,1.85) {Dirac kernel $\Dirac{M}$};
  \node[font=\scriptsize] at (1.0,1.5) {carry, accumulator};
  \foreach \i/\c in {0/20,1/45,2/30,3/60,4/15}{\foreach \j/\e in {0/35,1/10,2/55,3/25,4/40}{
     \pgfmathtruncatemacro{\v}{mod(\c+\e*3+\i*7+\j*11,60)+10}
     \fill[blue!\v] (2.6+\i*0.4,\j*0.4+2.2) rectangle ++(0.4,0.4);
     \draw[gray!60] (2.6+\i*0.4,\j*0.4+2.2) rectangle ++(0.4,0.4);}}
  \node at (3.6,1.85) {full kernel $W_\ell$};
  \node[font=\scriptsize] at (3.6,1.5) {block evaluation};
  \begin{scope}[xshift=5.6cm]
  \node[font=\small\bfseries] at (-0.3,4.55) {(b)};
  \node[font=\scriptsize] at (1.6,4.35) {zero padding};
  \node[font=\scriptsize] at (6.4,4.35) {image pixels $p\in\Grid$};
  \foreach \k in {0,1}{\node[px,fill=white] at (0.8+\k*1.6,3.75) {$0$};}
  \foreach \k/\t in {2/{\sigma(a{+}\delta x_{p_1})},3/{\sigma(a{+}\delta x_{p_2})},4/{\sigma(a{+}\delta x_{p_3})},5/{\cdots}}{\node[px,fill=gray!20] at (0.8+\k*1.6,3.75) {$\t$};}
  \node[anchor=west,font=\scriptsize] at (9.7,3.75) {stored $P$, zero-extended};
  \foreach \k in {0,1}{\node[px,fill=red!15] at (0.8+\k*1.6,3.0) {$\sigma(a)$};}
  \foreach \k/\t in {2/{\sigma(a{+}\delta x_{p_1})},3/{\sigma(a{+}\delta x_{p_2})},4/{\sigma(a{+}\delta x_{p_3})},5/{\cdots}}{\node[px,fill=gray!20] at (0.8+\k*1.6,3.0) {$\t$};}
  \node[anchor=west,font=\scriptsize] at (9.7,3.0) {needed so that $\dec=0$ outside $\Grid$};
  \foreach \k in {0,1}{\node[px,fill=white] at (0.8+\k*1.6,2.25) {$0$};}
  \foreach \k in {2,3,4,5}{\node[px,fill=yellow!35] at (0.8+\k*1.6,2.25) {$\sigma(\theta)$};}
  \node[anchor=west,font=\scriptsize] at (9.7,2.25) {mask $\mu=\sigma(\theta)\ind_\Grid$};
  \draw[very thick,densely dashed] (3.2,1.85) -- (3.2,4.2);
  \node[font=\scriptsize,align=center] at (4.8,1.5) {a kernel acting on $\mu$ corrects the decoding offset\\ exactly where the convolution window meets the image};
  \end{scope}
  \begin{scope}[yshift=-4.4cm]
  \node[font=\small\bfseries] at (-0.2,4.3) {(c)};
  \foreach \X/\lab in {1.2/{h_{\ell-1}},5.0/{h_{\ell}}}{
    \draw[fill=violet!20] (\X-0.6,0.2) rectangle (\X+0.6,0.85) node[midway]{$Q$};
    \draw[fill=blue!25] (\X-0.6,0.85) rectangle (\X+0.6,2.15) node[midway]{$U$};
    \draw[fill=yellow!35] (\X-0.6,2.15) rectangle (\X+0.6,2.5) node[midway,font=\scriptsize]{$\mu$};
    \draw[fill=gray!20] (\X-0.6,2.5) rectangle (\X+0.6,3.4) node[midway]{$P$};
    \node[font=\scriptsize] at (\X,-0.1) {$\lab$};
  }
  \draw[decorate,decoration={brace,amplitude=3pt}] (0.45,2.5) -- node[left=3pt,font=\scriptsize]{$C$} (0.45,3.4);
  \draw[decorate,decoration={brace,amplitude=3pt}] (0.45,2.15) -- node[left=3pt,font=\scriptsize]{$1$} (0.45,2.5);
  \draw[decorate,decoration={brace,amplitude=3pt}] (0.45,0.85) -- node[left=3pt,font=\scriptsize]{$n$} (0.45,2.15);
  \draw[decorate,decoration={brace,amplitude=3pt}] (0.45,0.2) -- node[left=3pt,font=\scriptsize]{$K$} (0.45,0.85);
  \draw[arr,gray!60!black] (1.8,3.0) -- node[above,font=\scriptsize]{(1)} (4.4,3.0);
  \draw[arr,blue!60!black] (1.8,2.75) -- (4.4,1.65);
  \draw[arr,blue!60!black] (1.8,2.32) -- node[pos=0.35,below,font=\scriptsize]{(3)} (4.4,1.45);
  \draw[arr,yellow!50!black] (1.8,2.4) -- node[above,font=\scriptsize,pos=0.5]{(2)} (4.4,2.32);
  \draw[arr,violet!70!black] (1.8,1.2) -- (4.4,0.62);
  \draw[arr,violet!70!black] (1.8,0.5) -- node[below,font=\scriptsize]{(4)} (4.4,0.45);
  \node[anchor=west,font=\footnotesize,align=left] at (6.2,1.8) {%
    \begin{tabular}{@{}r@{\ \ }l@{}}
    (1) & $P_\ell=\sigma\big(\tfrac{1}{\sigma'(a)}\Dirac{\Id_C}\conv P_{\ell-1}+\text{bias}\big)$,\quad $\dec(P_\ell)=\tau_\delta(\hat x_{\ell-1})$\\[3pt]
    (2) & $\mu=\sigma(\theta)$ on $\Grid$ (zero kernel, bias $\theta$)\\[3pt]
    (3) & $U_\ell=\sigma\big(\tfrac{1}{\delta\sigma'(a)}W_\ell\conv P_{\ell-1}+Z_\ell\conv\mu+b_\ell\big)=\sigma(W_\ell\conv\hat x_{\ell-1}+b_\ell)$\\[3pt]
    (4) & $Q_\ell=\sigma\big(\tfrac{1}{\sigma'(a)}\Dirac{\Id_K}\conv Q_{\ell-1}+\delta A_{\ell-1}\conv U_{\ell-1}+\text{bias}\big)$,\quad $\dec(Q_\ell)=\hat s_\ell$
    \end{tabular}};
  \end{scope}
\end{tikzpicture}}
\caption{Ingredients of the smooth convolutional serialization. (a)~Carry and accumulator channels use Dirac kernels (only the centre tap is non-zero), while block channels use full kernels. (b)~Boundary obstruction: zero padding stores $0$ outside the image, but the smooth decoding requires $\sigma(a)$ there. The mask channel $\mu$ marks the image region and allows an exact correction. (c)~Channel layout of one hidden layer ($m=C+1+n+K$ channels) and the maps between consecutive layers.}
\label{fig:cnn}
\end{figure}

We now combine the smooth carry of Section~\ref{sec:smooth-ff} with the convolutional calculus of Section~\ref{sec:relu-cnn}. A direct combination fails at the image boundary whenever $\sigma(a)\neq0$. We first make this obstruction precise, then remove it with a single additional \emph{mask channel}, and finally prove the main quantitative result. Fig.~\ref{fig:cnn} summarizes the ingredients.

\subsection{The boundary obstruction}

A naive transfer of~\eqref{eq:smooth-matrices} to convolutions replaces $W_\ell$ by the kernel $W_\ell$ and the bias correction $-\frac{\sigma(a)}{\delta\sigma'(a)}W_\ell\one$ by $-\frac{\sigma(a)}{\delta\sigma'(a)}\sum_{c,q}W_{\ell,\cdot,c}[q]$.

\begin{proposition}[Boundary obstruction]\label{prop:boundary}
Let $P=\sigma(a+\delta\hat x)\in\R^{C\times\Grid}$ for some $\hat x$. For the naive transfer, the block pre-activation at pixel $p\in\Grid$ and channel $o$ differs from the correct value $(W_\ell\conv\hat x)_o[p]+b_{\ell,o}$ by
\begin{equation}\label{eq:boundary-error}
-\frac{\sigma(a)}{\delta\,\sigma'(a)}\sum_{c=1}^{C}\ \sum_{q\in\Omega_r:\ p+q\notin\Grid}W_{\ell,o,c}[q].
\end{equation}
In the interior (where the window lies inside $\Grid$) the error vanishes. At boundary pixels it is of order $1/\delta$ whenever $\sigma(a)\neq0$ and the boundary tap sums do not vanish. In that case the boundary pre-activations diverge as $\delta\to0$, and the error bound of Theorem~\ref{thm:smooth-ff} does not carry over to the naive construction.
\end{proposition}
\begin{proof}
The naive pre-activation is $\frac{1}{\delta\sigma'(a)}(W_\ell\conv P)_o[p]-\frac{\sigma(a)}{\delta\sigma'(a)}\sum_{c,q\in\Omega_r}W_{\ell,o,c}[q]+b_{\ell,o}$. The correct value uses the zero extension of $\hat x=\dec(P)$, i.e.\ $\sum_{c,q}W_{\ell,o,c}[q]\,\ind_\Grid(p+q)\,\frac{P_c[p+q]-\sigma(a)}{\delta\sigma'(a)}+b_{\ell,o}$. The terms containing $P$ coincide, because $\Ext P$ also vanishes outside~$\Grid$. The constant terms differ exactly by the sum over taps with $p+q\notin\Grid$, which is~\eqref{eq:boundary-error}. This is an instance of Lemma~\ref{lem:conv}(iv): the decoding is affine with offset $-\sigma(a)/(\delta\sigma'(a))\neq0$.
\end{proof}

For $\tanh$ and GELU with $a=0$ we have $\sigma(a)=0$, and the obstruction disappears. For the sigmoid (where $\sigma(0)=\tfrac12$) or softplus it is real.

\subsection{The mask channel}

Since $\sigma'(a)\neq0$, $\sigma$ is not identically zero. Choose $\theta\in\R$ with $\sigma(\theta)\neq0$ and define the \emph{mask channel} $\mu=\sigma(\theta)\ind_\Grid\in\R^{1\times\Grid}$, i.e.\ the constant $\sigma(\theta)$ on the grid. It is produced in every layer by a zero kernel and bias~$\theta$, and its zero extension is $\sigma(\theta)\ind_\Grid$ on $\Z^2$.

\begin{lemma}[Exact decoding with a mask]\label{lem:mask}
For a kernel $W\in\R^{n\times C\times\Omega_r}$ define the correction kernel $Z\in\R^{n\times1\times\Omega_r}$ by
\begin{equation}\label{eq:mask-kernel}
Z_{o,1}[q]=-\frac{\sigma(a)}{\delta\,\sigma'(a)\,\sigma(\theta)}\sum_{c=1}^CW_{o,c}[q].
\end{equation}
Then, for every $P\in\R^{C\times\Grid}$, $\ \frac{1}{\delta\sigma'(a)}\,W\conv P+Z\conv\mu=W\conv\dec(P)$.
\end{lemma}
\begin{proof}
By~\eqref{eq:conv}, $(W\conv\dec(P))_o[p]=\sum_{c,q}W_{o,c}[q]\,\ind_\Grid(p+q)\,\frac{P_c[p+q]-\sigma(a)}{\delta\sigma'(a)}$. The part containing $P_c$ equals $\frac{1}{\delta\sigma'(a)}(W\conv P)_o[p]$. The remaining part is $-\frac{\sigma(a)}{\delta\sigma'(a)}\sum_q\big(\sum_cW_{o,c}[q]\big)\ind_\Grid(p+q)$. On the other hand, $(Z\conv\mu)_o[p]=\sum_qZ_{o,1}[q]\,\sigma(\theta)\ind_\Grid(p+q)$, which is the same expression by~\eqref{eq:mask-kernel}.
\end{proof}

Carry and accumulator updates use only Dirac kernels. They are therefore evaluated at the centre pixel, which always lies in~$\Grid$, and their affine decoding can be handled by biases as in~\eqref{eq:smooth-matrices}. The block convolution $A_{\ell-1}\conv U_{\ell-1}$ needs no correction either: $U_{\ell-1}$ is stored as is and zero-extended exactly as the block outputs of the shallow network. The mask is needed only for the block evaluation from the carried input.

\subsection{Construction and main theorem}

The hidden state is
\begin{equation}\label{eq:smooth-cnn-state}
h_\ell=\big(P_\ell,\ \mu,\ U_\ell,\ Q_\ell\big)\in\R^{(C+1+n+K)\times\Grid},
\end{equation}
where the mask channel is omitted if $\sigma(a)=0$. The layers are the following convolutions, with all kernels embedded into $\Omega_\kappa$, $\kappa=\max\{r,r'\}$.
\begin{itemize}
\item \emph{Layer 1} (input $x$): $P_1=\sigma(a+\delta\,\Dirac{\Id_C}\conv x)$, $\mu=\sigma(\theta)$, $U_1=\sigma(W_1\conv x+b_1)$, $Q_1=\sigma(a)\one$.
\item \emph{Layer $\ell=2,\dots,L$} (input $h_{\ell-1}$):
\begin{align}
P_\ell&=\sigma\Big(\tfrac{1}{\sigma'(a)}\Dirac{\Id_C}\conv P_{\ell-1}+a-\tfrac{\sigma(a)}{\sigma'(a)}\Big),\label{eq:cnn-P}\\
U_\ell&=\sigma\Big(\tfrac{1}{\delta\sigma'(a)}W_\ell\conv P_{\ell-1}+Z_\ell\conv\mu+b_\ell\Big),\label{eq:cnn-U}\\
Q_\ell&=\sigma\Big(\tfrac{1}{\sigma'(a)}\Dirac{\Id_K}\conv Q_{\ell-1}+\delta A_{\ell-1}\conv U_{\ell-1}+a-\tfrac{\sigma(a)}{\sigma'(a)}\Big),\label{eq:cnn-Q}
\end{align}
and $\mu=\sigma(\theta)$, where $Z_\ell$ is the correction kernel~\eqref{eq:mask-kernel} of $W_\ell$.
\item \emph{Read-out:} $g_\delta(x)=\Read\big(A_L\conv U_L+\dec(Q_L)\big)+c$, where $\dec(Q_L)=\frac{1}{\delta\sigma'(a)}\Dirac{\Id_K}\conv Q_L-\frac{\sigma(a)}{\delta\sigma'(a)}$.
\end{itemize}

\begin{lemma}[Represented quantities, CNN]\label{lem:cnn-represent}
Define pixel-wise $\hat x_1=\tau_\delta(x)$, $\hat x_\ell=\tau_\delta(\hat x_{\ell-1})$, and
\[
\hat u_1=u_1,\quad \hat u_\ell=\sigma(W_\ell\conv\hat x_{\ell-1}+b_\ell),\quad \hat s_1=0,\quad \hat s_\ell=\tau_\delta\big(\hat s_{\ell-1}+A_{\ell-1}\conv\hat u_{\ell-1}\big).
\]
Then $\dec(P_\ell)=\hat x_\ell$, $U_\ell=\hat u_\ell$ and $\dec(Q_\ell)=\hat s_\ell$ for all $\ell\in[L]$, and $g_\delta(x)=\Read(A_L\conv\hat u_L+\hat s_L)+c$.
\end{lemma}
\begin{proof}
For $P_\ell$ and $Q_\ell$ the argument is the pixel-wise computation of Lemma~\ref{lem:smooth-represent}, which applies because Dirac kernels act pixel-wise (Lemma~\ref{lem:conv}(i)). The term $\delta A_{\ell-1}\conv U_{\ell-1}$ involves the stored map $U_{\ell-1}=\hat u_{\ell-1}$ and its zero extension, exactly as in the definition of $\hat s_\ell$. For $U_\ell$, Lemma~\ref{lem:mask} shows that the pre-activation in~\eqref{eq:cnn-U} equals $W_\ell\conv\dec(P_{\ell-1})+b_\ell=W_\ell\conv\hat x_{\ell-1}+b_\ell$, including at boundary pixels. If $\sigma(a)=0$, then $Z_\ell=0$ and the mask can be dropped. The read-out formula follows by substitution.
\end{proof}

\begin{theorem}[Main result: $\varepsilon$--$\delta$ serialization of smooth CNNs]\label{thm:smooth-cnn}
Let Assumption~\ref{ass:smooth} hold and let $f$ be a shallow CNN~\eqref{eq:shallow-cnn} with activation $\sigma$, stride~$1$, zero padding and read-out $\Read\in\{\mathrm{id},\GAP\}$. Let $L\in\N$, $n=\lceil N/L\rceil$, and let $\Kset\subseteq\{x\in\R^{C\times\Grid}:\ninf{x}\le R\}$ be compact. Define $\omega,\alpha,B_S,B,I,\Lambda,\Gamma_L$ as in Theorem~\ref{thm:smooth-ff}, with the matrix norms replaced by the kernel norms of Section~\ref{sec:relu-cnn} and $\ninf{\cdot}$ taken over channels and pixels, and let $\rho(\delta)$ be as in Lemma~\ref{lem:carry}. If $\delta\le1/B$ and $\Gamma_L\rho(\delta)\le1$, then the deep CNN $g_\delta$ constructed above, with
\[
m=C+n+K+\mathbf{1}[\sigma(a)\neq0]
\]
channels, $L$ hidden layers and kernel size $\kappa=\max\{r,r'\}$, satisfies
\begin{equation}\label{eq:smooth-cnn-bound}
\sup_{x\in\Kset}\ninf{g_\delta(x)-f(x)}\le\Gamma_L\,\rho(\delta).
\end{equation}
The right-hand side is $\mathcal{O}(L^2\delta)$, or $\mathcal{O}(L^2\delta^2)$ under Assumption~\ref{ass:smooth-odd}. Moreover, $\Gamma_L$ and $\rho$ can be bounded independently of the image size $H_1\times H_2$, since $B_S\le\sum_j\ninf{A_j}\max_{t\in I}|\sigma(t)|$.
\end{theorem}

\begin{proof}
By Lemma~\ref{lem:cnn-represent}, $g_\delta$ is described by the recursions for $\hat x_\ell,\hat u_\ell,\hat s_\ell$. These have the same form as~\eqref{eq:hat-x}--\eqref{eq:hat-s}, with matrix products replaced by convolutions and all operations applied pixel-wise. We repeat the four steps of the proof of Theorem~\ref{thm:smooth-ff} and indicate the required modifications.
\begin{itemize}
\item \emph{Step 1} is pixel-wise and unchanged: $\ninf{\hat x_\ell-x}\le\ell\rho$ for $\ell\le L-1$, and $\ninf{\hat x_\ell}\le R+1$.
\item \emph{Step 2.} The pre-activations $W_\ell\conv\hat x_{\ell-1}+b_\ell$ and $W_\ell\conv x+b_\ell$ lie in $I$, because $\ninf{W_\ell\conv z}\le\ninf{W_\ell}\ninf{z}$ (this uses $\ninf{\Ext z}=\ninf{z}$). The same bound gives
\[
\eta_\ell\le\Lambda\ninf{W_\ell\conv(\hat x_{\ell-1}-x)}\le\Lambda\omega(\ell-1)\rho .
\]
Here linearity of the convolution in its input is essential. It holds because both $\hat x_{\ell-1}$ and $x$ are zero-extended, which the mask guarantees (Lemma~\ref{lem:mask}).
\item \emph{Step 3} is unchanged, with $\ninf{A_\ell\conv(\hat u_\ell-u_\ell)}\le\alpha\eta_\ell$.
\item \emph{Step 4.} $g_\delta(x)-f(x)=\Read\big((\hat s_L-S_L)+A_L\conv(\hat u_L-u_L)\big)$. Both read-outs are non-expansive in $\ninf{\cdot}$ (for $\GAP$, an average is bounded by the maximum), so $\ninf{g_\delta(x)-f(x)}\le r_L+\alpha\eta_L\le\Gamma_L\rho$.
\end{itemize}
Finally, $\ninf{S_\ell}\le\sum_{j<\ell}\ninf{A_j}\ninf{u_j}\le\sum_j\ninf{A_j}\max_{t\in I}|\sigma(t)|$, and none of the constants involves $|\Grid|$.
\end{proof}

\begin{corollary}[Preserved classification]\label{cor:cnn-margin}
Under the assumptions of Theorem~\ref{thm:smooth-cnn} with $\Read=\GAP$, if $\Gamma_L\rho(\delta)<\gamma/2$ for the smallest logit margin $\gamma$ of $f$ on a finite data set, then $g_\delta$ and $f$ predict the same class for every image of the data set.
\end{corollary}
\begin{proof}
Identical to Corollary~\ref{cor:margin}.
\end{proof}

\begin{corollary}[Strided smooth CNNs]\label{cor:smooth-stride}
If the first convolution of $f$ has stride $s$ dividing $H_1,H_2$, then Theorem~\ref{thm:smooth-cnn} holds with $Cs^2+n+K+\mathbf{1}[\sigma(a)\neq0]$ channels, a first layer of stride~$s$ and kernel size $\max\{r_s,r'\}$ in the subsequent layers.
\end{corollary}
\begin{proof}
Apply Proposition~\ref{prop:stride} to rewrite $f$ as a stride-$1$ shallow CNN in $\Sd_sx$, then apply Theorem~\ref{thm:smooth-cnn}. The encoding $\sigma(a+\delta\,\Sd_sx)$ is a stride-$s$ convolution of $x$ followed by $\sigma$. The bound on $\ninf{\Sd_sx}$ equals the bound on $\ninf{x}$.
\end{proof}

\begin{remark}[Circular padding]\label{rem:circular}
With circular padding the periodic extension commutes with affine channel-wise maps. The boundary obstruction then does not arise, and the mask channel is unnecessary for every $\sigma$.
\end{remark}

\begin{remark}[Comparison with universal approximation results]
Hwang and Kang~\cite{hwang2023fcnn} prove density of deep narrow fully convolutional networks with $c_x+c_y+2$ channels under the same activation assumption. Our width $C+n+K(+1)$ reduces to $C+K+1$ or $C+K+2$ for $n=1$, which matches their channel count. The difference is that Theorem~\ref{thm:smooth-cnn} transforms a \emph{given} network and quantifies the error in terms of its weights. A density statement guarantees existence of an approximating network but does not provide this transformation.
\end{remark}
\section{Experiments}\label{sec:experiments}

We verify the constructions numerically. All networks are first trained as shallow networks and then transformed \emph{without any retraining}. All computations use double precision (see Remark~\ref{rem:conditioning}). We report the accuracy of the shallow and the deep network on held-out data, the fraction of identical predictions (\emph{agreement}) and the maximal absolute deviation of the logits over the test set.

\paragraph{Feed-forward setting.}
The data set is a two-dimensional, three-class spiral with Gaussian angular noise (standard deviation $0.25$), $400$ points per class and a $70/30$ train/test split ($d=2$, $K=3$). The shallow network has $N=240$ hidden units. It is trained with full-batch Adam~\cite{kingma2015adam} (learning rate $10^{-2}$, $4000$ steps) on the cross-entropy loss. ReLU networks are serialized with Theorem~\ref{thm:relu-ff} and $\tanh$ networks with Theorem~\ref{thm:smooth-ff} ($a=0$).

\paragraph{Convolutional setting.}
Inputs are $3\times16\times16$ images of three classes (horizontal, vertical and diagonal sinusoidal stripes with random frequency, phase and channel gains, plus Gaussian pixel noise of standard deviation $0.8$), with $900$ training and $600$ test images. The shallow CNN has $N=64$ channels, $5\times5$ kernels, stride~$1$, zero padding and a $\GAP$ read-out ($r'=1$). It is trained with Adam (learning rate $10^{-2}$, $600$ steps). ReLU CNNs are serialized with Theorem~\ref{thm:relu-cnn} and $\tanh$ CNNs with Theorem~\ref{thm:smooth-cnn} (no mask, since $\tanh(0)=0$).

\begin{table}[t]
\caption{Exact serialization of a ReLU feed-forward network ($N=240$, $d=2$, $K=3$; shallow network: 1{,}443 parameters, 1{,}200 weights). ``Dense'' counts all entries of the weight matrices and biases, ``nnz'' the non-zero weights (Proposition~\ref{prop:params}). Test accuracy is $1.000$ for both networks and agreement is $100\%$ in all cases.}\label{tab:ff-relu}
\centering\footnotesize
\begin{tabular}{@{}rrrrc@{}}
\toprule
$L$ & width $m$ & dense params & nnz weights & $\max|f-g|$\\
\midrule
2 & 130 & 17{,}813 & 1{,}826 & $1.8\times10^{-14}$\\
4 & 70 & 15{,}333 & 2{,}158 & $2.1\times10^{-14}$\\
8 & 40 & 11{,}723 & 2{,}372 & $2.8\times10^{-14}$\\
12 & 30 & 10{,}413 & 2{,}486 & $2.1\times10^{-14}$\\
24 & 20 & 9{,}783 & 2{,}728 & $2.5\times10^{-14}$\\
40 & 16 & 10{,}707 & 3{,}004 & $2.5\times10^{-14}$\\
\bottomrule
\end{tabular}
\end{table}

\paragraph{Exactness for ReLU.}
Table~\ref{tab:ff-relu} confirms Theorem~\ref{thm:relu-ff}. For every number of blocks, from $L=2$ (width $130$) to $L=40$ (width $16$, i.e.\ $15$ times narrower than the shallow network), the deviation is at the level of floating-point rounding. Evaluated on $2000$ random inputs with $\ninf{x}$ of order $50$, far outside the training distribution, the maximal deviation for $L=8$ is $5.5\times10^{-12}$. This illustrates that exactness holds on all of~$\R^d$ and not just on the data. The non-zero weight counts agree exactly with Proposition~\ref{prop:params}. The dense counts are large because the hidden matrices are stored as full $m\times m$ arrays.

\begin{table}[t]
\caption{Serialization of a $\tanh$ feed-forward network ($N=240$) for various scales $\delta$. Shallow test accuracy: $1.000$.}\label{tab:ff-tanh}
\centering\footnotesize
\begin{tabular}{@{}l cc cc cc@{}}
\toprule
& \multicolumn{2}{c}{$L=4$, $m=65$} & \multicolumn{2}{c}{$L=8$, $m=35$} & \multicolumn{2}{c}{$L=24$, $m=15$}\\
\cmidrule(lr){2-3}\cmidrule(lr){4-5}\cmidrule(l){6-7}
$\delta$ & acc. & $\max|f-g|$ & acc. & $\max|f-g|$ & acc. & $\max|f-g|$\\
\midrule
$1$ & 0.539 & $2.3\times10^{1}$ & 0.475 & $2.4\times10^{1}$ & 0.336 & $2.2\times10^{1}$\\
$0.3$ & 0.972 & $1.4\times10^{1}$ & 0.764 & $1.9\times10^{1}$ & 0.636 & $2.1\times10^{1}$\\
$0.1$ & 1.000 & $8.9\times10^{0}$ & 1.000 & $1.1\times10^{1}$ & 0.964 & $1.5\times10^{1}$\\
$0.03$ & 1.000 & $2.2\times10^{0}$ & 1.000 & $3.8\times10^{0}$ & 1.000 & $7.9\times10^{0}$\\
$0.01$ & 1.000 & $2.9\times10^{-1}$ & 1.000 & $6.0\times10^{-1}$ & 1.000 & $1.9\times10^{0}$\\
$0.001$ & 1.000 & $2.9\times10^{-3}$ & 1.000 & $6.3\times10^{-3}$ & 1.000 & $2.2\times10^{-2}$\\
\bottomrule
\end{tabular}
\end{table}

\begin{table}[t]
\caption{Serialization of shallow CNNs ($N=64$ channels, $5\times5$ kernels, $C=K=3$). Shallow test accuracy: $1.000$. Top: ReLU (Theorem~\ref{thm:relu-cnn}); agreement is $100\%$ in all cases. Bottom: $\tanh$ (Theorem~\ref{thm:smooth-cnn}).}\label{tab:cnn}
\centering\footnotesize
\begin{tabular}{@{}lrrcc@{}}
\toprule
activation & $L$ & channels $m$ & test acc.\ (deep) & $\max|f-g|$\\
\midrule
ReLU & 2 & 44 & 1.000 & $2.7\times10^{-14}$\\
ReLU & 4 & 28 & 1.000 & $3.0\times10^{-14}$\\
ReLU & 8 & 20 & 1.000 & $2.7\times10^{-14}$\\
ReLU & 16 & 16 & 1.000 & $3.2\times10^{-14}$\\
\midrule
$\tanh$, $\delta=0.3$ & 4 & 22 & 1.000 & $5.1\times10^{0}$\\
$\tanh$, $\delta=0.1$ & 4 & 22 & 1.000 & $2.5\times10^{0}$\\
$\tanh$, $\delta=0.01$ & 4 & 22 & 1.000 & $5.1\times10^{-2}$\\
$\tanh$, $\delta=0.001$ & 4 & 22 & 1.000 & $5.2\times10^{-4}$\\
$\tanh$, $\delta=0.3$ & 8 & 14 & 0.992 & $6.5\times10^{0}$\\
$\tanh$, $\delta=0.1$ & 8 & 14 & 1.000 & $3.6\times10^{0}$\\
$\tanh$, $\delta=0.01$ & 8 & 14 & 1.000 & $1.2\times10^{-1}$\\
$\tanh$, $\delta=0.001$ & 8 & 14 & 1.000 & $1.2\times10^{-3}$\\
\bottomrule
\end{tabular}
\end{table}

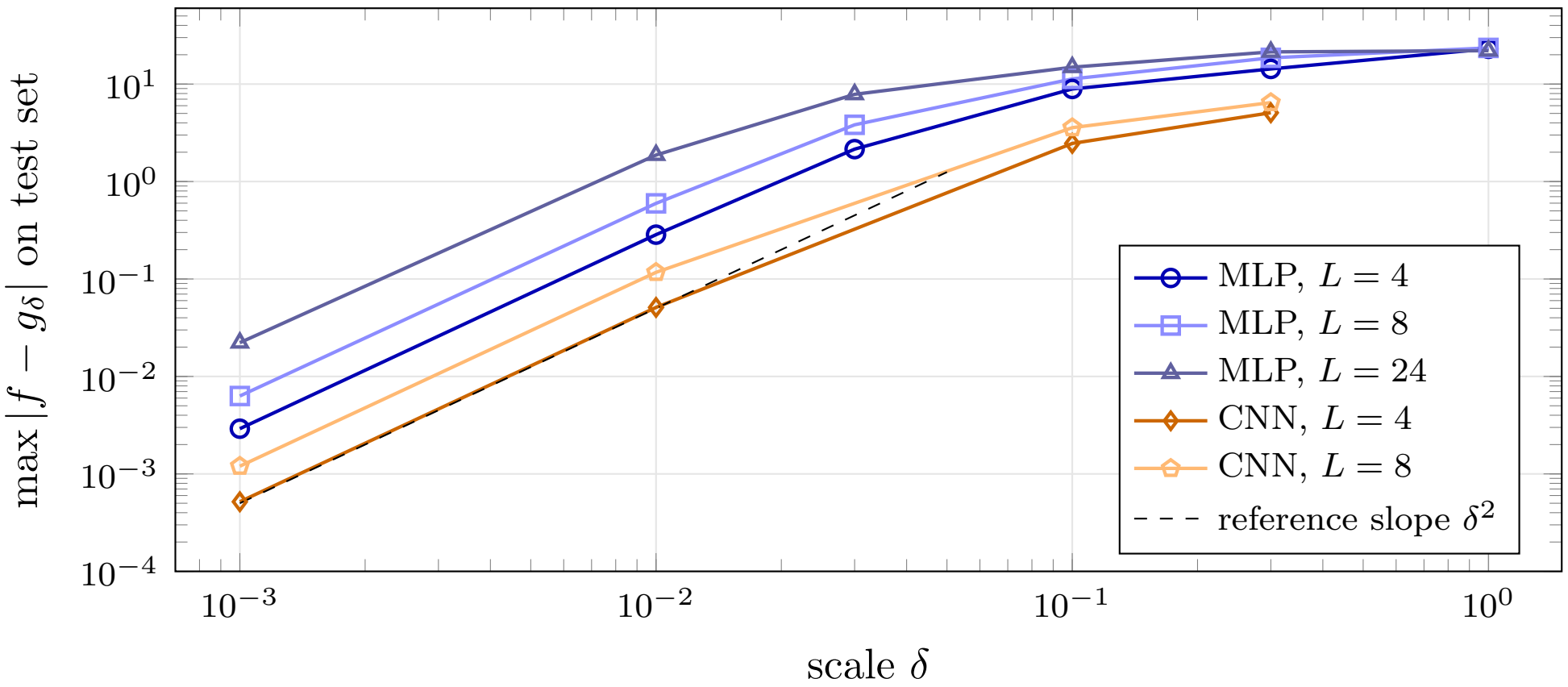
\begin{figure}[t]
\centering
\begin{tikzpicture}
\begin{loglogaxis}[
  width=0.82\textwidth, height=6.2cm,
  xlabel={scale $\delta$}, ylabel={$\max|f-g_\delta|$ on test set},
  xmin=7e-4, xmax=1.5, ymin=1e-4, ymax=60,
  legend pos=south east, legend style={font=\scriptsize,cells={anchor=west}},
  grid=major, grid style={gray!20}, tick label style={font=\scriptsize}, label style={font=\small}]
\addplot[mark=o,blue!70!black,thick] coordinates {(1,23.0) (0.3,14.3) (0.1,8.91) (0.03,2.15) (0.01,0.285) (0.001,2.91e-3)};
\addlegendentry{MLP, $L=4$}
\addplot[mark=square,blue!45,thick] coordinates {(1,23.5) (0.3,18.6) (0.1,11.3) (0.03,3.82) (0.01,0.597) (0.001,6.30e-3)};
\addlegendentry{MLP, $L=8$}
\addplot[mark=triangle,blue!25!gray,thick] coordinates {(1,22.0) (0.3,21.4) (0.1,14.9) (0.03,7.85) (0.01,1.87) (0.001,2.22e-2)};
\addlegendentry{MLP, $L=24$}
\addplot[mark=diamond,orange!80!black,thick] coordinates {(0.3,5.08) (0.1,2.46) (0.01,5.11e-2) (0.001,5.18e-4)};
\addlegendentry{CNN, $L=4$}
\addplot[mark=pentagon,orange!55,thick] coordinates {(0.3,6.46) (0.1,3.57) (0.01,0.117) (0.001,1.20e-3)};
\addlegendentry{CNN, $L=8$}
\addplot[dashed,black,domain=1e-3:0.05,samples=2] {500*x^2};
\addlegendentry{reference slope $\delta^2$}
\end{loglogaxis}
\end{tikzpicture}
\caption{Maximal logit deviation of serialized $\tanh$ networks as a function of $\delta$ (data of Tables~\ref{tab:ff-tanh} and~\ref{tab:cnn}). For small $\delta$ all curves follow the slope $\delta^2$ predicted by Theorems~\ref{thm:smooth-ff} and~\ref{thm:smooth-cnn} under Assumption~\ref{ass:smooth-odd}. A larger $L$ shifts the curves upward, consistent with the factor $\Gamma_L$.}
\label{fig:rate}
\end{figure}

\paragraph{Convergence rate for smooth activations.}
Tables~\ref{tab:ff-tanh} and~\ref{tab:cnn} and Fig.~\ref{fig:rate} confirm the $\varepsilon$--$\delta$ statements. Since $\tanh$ satisfies Assumption~\ref{ass:smooth-odd} at $a=0$, the error should decrease like $\delta^2$. Between $\delta=10^{-2}$ and $\delta=10^{-3}$ it decreases by factors of $98$ ($L=4$), $95$ ($L=8$) and $84$ ($L=24$) in the feed-forward case, and by $99$ and $98$ in the convolutional case. For a fixed $\delta$, the error grows with~$L$, as predicted by $\Gamma_L$. For large $\delta$ the linearization is poor, and the deep network computes a substantially different function. In line with Corollary~\ref{cor:margin}, the predictions are preserved long before the logit error becomes small, because the margins of the trained networks are large. For example, at $\delta=0.1$ and $L=8$ the accuracy is unchanged although the logits deviate by about~$11$.

\paragraph{Remarks on the experimental scope.}
The synthetic tasks are easy, and both networks reach perfect test accuracy. The informative quantity is therefore the logit deviation rather than the accuracy. The theorems are deterministic statements about the transformed network and do not depend on the data distribution. The experiments serve to validate the constructions and the predicted rates, not to benchmark performance.

\section{Discussion}\label{sec:discussion}

\paragraph{What is new and what is known.}
The principle of serializing hidden units into a deep narrow network with input-carrying channels is known from universal approximation theory~\cite{kidger2020deepnarrow,vardi2022width,hwang2023fcnn}. Our contribution is a systematic, network-to-network version of this principle. It consists of the tunable block size, which gives a continuous width--depth trade-off, explicit and implementation-ready weights, exact parameter counts, quantitative error bounds in terms of the given weights, and the convolutional development: padding consistency, the boundary obstruction and mask channel, strides, and the pipelined serialization of inverted residual blocks.

\paragraph{Limitations.}
(i)~The serialization is a reparameterization, not a compression. It roughly doubles the number of non-zero weights in the ReLU case (Proposition~\ref{prop:params}), and dense storage is wasteful. (ii)~The smooth construction requires weights of size $1/\delta$, which interacts with finite precision (Remark~\ref{rem:conditioning}). (iii)~We only serialize a single wide layer whose output is consumed linearly. For deep wide networks, each wide layer can be serialized as long as the following layer is narrow, because the accumulator must hold the pre-activations of the next layer. Fully general deep targets require recomputation as in~\cite{vardi2022width}, with a blow-up in depth. (iv)~Max pooling is only sketched, and attention layers are not covered.

\paragraph{Open questions.}
Several directions remain open.
\begin{itemize}
\item \emph{Trainability.} Are serialized networks good initializations for further training of deep narrow architectures, in the spirit of Net2Net~\cite{chen2016net2net} and DiracNets~\cite{zagoruyko2017diracnets}? The carry channels act like identity skip connections, which suggests favourable optimization behaviour.
\item \emph{Merging.} The sum $\sum_if_i$ of several shallow networks is a shallow network whose hidden units are the union of the individual hidden units. Hence Theorem~\ref{thm:relu-ff} merges an ensemble into a single deep narrow network, with one or more blocks per member.
\item \emph{Transformers.} Each position-wise feed-forward sublayer $x\mapsto x+A\,\sigma(Wx+b)+c$ of a Transformer~\cite{vaswani2017attention} is a shallow wide network with a residual connection. Theorems~\ref{thm:relu-ff} and~\ref{thm:smooth-ff} (the latter with GELU and $a=0$) apply token-wise.
\item \emph{Sharper constants.} Can $\Gamma_L$ be reduced from $\mathcal{O}(L^2)$ to $\mathcal{O}(L)$, and can the bounded-domain width $n+d+K$ be pushed to the lower bound $d+1$ for $n=1$?
\end{itemize}

\section{Conclusion}\label{sec:conclusion}

We have shown that a trained shallow network can be transformed into a deeper and narrower network that computes the same function, exactly for ReLU and up to an explicit $\mathcal{O}(L^2\delta)$ or $\mathcal{O}(L^2\delta^2)$ error for smooth activations. The transformation is not unlimited: depth is necessary, and the width cannot drop below the input dimension. The transfer to convolutional networks requires Dirac kernels, a padding consistency argument, a space-to-depth reformulation for strides and, for smooth activations with $\sigma(a)\neq0$, a mask channel that removes a boundary obstruction. The resulting main theorem for smooth CNNs has constants that are independent

\section*{Statement on the use of generative AI}

This article was prepared with substantial assistance from Claude Opus~5.5,
a large language model developed by Anthropic, used through interactive
sessions between November and December~2026. The research question (whether a
trained shallow, wide network can be transformed into a deeper, narrower
network without a significant loss in accuracy) and the overall direction of
the work were provided by the author. Within this framework, the model
contributed to the mathematical formulation of the problem, the block
serialization constructions, the statements and proofs of the theorems,
lemmas and propositions, the literature search and the comparison with
related work, the NumPy implementation and execution of the numerical
experiments, the text of the manuscript, the bibliography, and the LaTeX/TikZ
source code from which all figures are rendered. No generative image models
were used; Figures~\ref{fig:overview}--\ref{fig:cnn} are diagrams typeset from
TikZ code, and Figure~\ref{fig:rate} plots the results of the reported
experiments.

In accordance with the Springer Nature policy on artificial intelligence, the
language model is not listed as an author, since authorship entails
accountability for the work that cannot be assigned to such a tool. The author
has reviewed and verified the mathematical arguments, checked references
against its original source, and reproduced the numerical experiments and
takes full responsibility for the content of this article, including any
remaining errors of the image resolution. Experiments confirm exactness for ReLU networks, the $\delta^2$ rate for $\tanh$ networks and preserved classification accuracy.

\backmatter

\bibliography{references}

\end{document}